\PassOptionsToPackage{table}{xcolor}
\documentclass[10pt,twocolumn,letterpaper]{article}

\usepackage[pagenumbers]{cvpr} 
\usepackage{booktabs,array,multirow}
\usepackage{xcolor}
\usepackage{colortbl}
\definecolor{tablevideo}{HTML}{EAF2F8}
\definecolor{tablegt}{HTML}{EFEFEF}
\definecolor{tableestimated}{HTML}{FBF0DC}
\usepackage{xspace}

\usepackage{microtype}

\makeatletter
\renewcommand\paragraph{\@startsection{paragraph}{4}{\z@}%
  {2.25ex \@plus .5ex \@minus .2ex}{-1em}{\normalfont\normalsize\bfseries}}
\makeatother

\AtBeginDocument{%
  \crefname{figure}{Figure}{Figures}%
  \Crefname{figure}{Figure}{Figures}%
  \crefname{table}{Table}{Tables}%
  \Crefname{table}{Table}{Tables}%
}

\definecolor{cvprblue}{rgb}{0.21,0.49,0.74}
\usepackage[pagebackref,breaklinks,colorlinks,allcolors=cvprblue]{hyperref}

\newcommand{\method}{DexTrust\xspace}
\newcommand{\tocpart}[1]{\par\medskip\noindent\textbf{#1}\par\smallskip}

\def\confName{CVPR}
\def\confYear{2027}

\title{\method: Learning Dexterous Manipulation from\\Noisy Hand-Object Estimates in Monocular Videos}

\author{%
Haoxuan Xu$^{1}$\hspace{0.42em}
Yinghao Liu$^{2}$\hspace{0.42em}
Chengfeng Zhao$^{1}$\hspace{0.42em}
Haoran Xu$^{1}$\hspace{0.42em}
Yao Sun$^{2,\dagger}$\hspace{0.42em}
Liang Pan$^{3,\dagger}$\hspace{0.42em}
Yuan Liu$^{1,\dagger}$\\[4pt]
{\normalsize $^{1}$The Hong Kong University of Science and Technology\quad
$^{2}$Harbin Institute of Technology, Shenzhen\quad
$^{3}$ACE Robotics}\\[2pt]
{\small $^{\dagger}$Corresponding authors}
}

\begin{document}
\twocolumn[{%
\renewcommand\twocolumn[1][]{#1}%
\maketitle
\begin{center}
  \captionsetup{type=figure}
  \includegraphics[width=\textwidth]{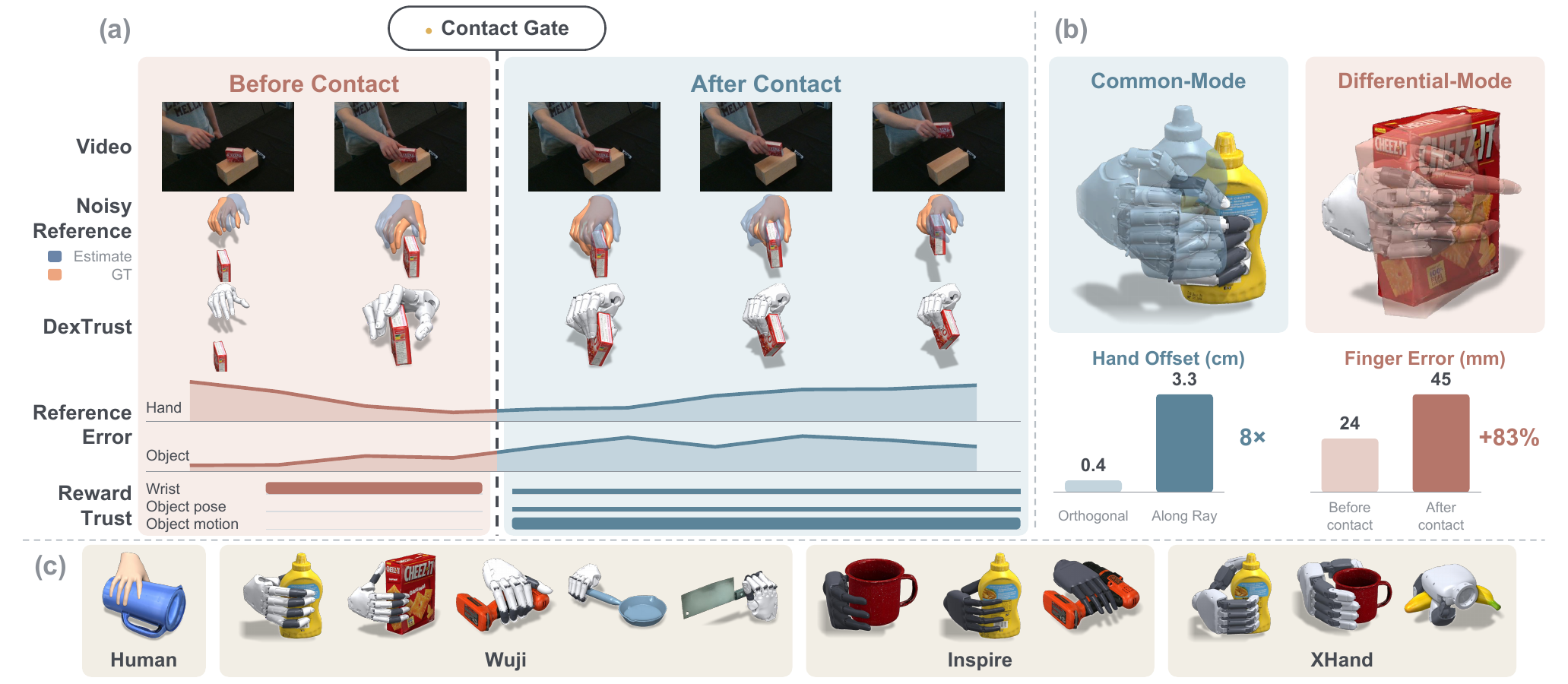}
    \captionof{figure}{\textbf{Learning from noisy video references with \method.}
    (a)~A monocular video provides a noisy reference. \method trusts the wrist before contact and object motion after contact.
    (b)~Common-mode error displaces the whole hand; differential-mode error distorts hand shape and object motion.
    (c)~Results with the Wuji, Inspire, and XHand hands.}
  \label{fig:teaser}
\end{center}

}]
\begin{abstract}
Learning dexterous manipulation from human videos is important for scaling robot skills.
A common approach estimates the hand and object poses from a monocular video and learns the task with reinforcement learning (RL) in simulation.
However, the estimated poses are inevitably noisy, and residual errors can remain even after reference refinement.
We observe that the reference errors that affect task success change at contact: an error of the whole hand slows down learning before contact, and an error of the fingers can break the grasp after contact.
Based on this observation, we present \method, a residual RL framework that decides which part of the reference to trust, and when.
A tactile contact gate detects contact from fingertip forces.
Before contact, the reward follows the hand--object distance in simulation, and after contact, it follows the motion of the reference object.
\method further corrects the bias of the reference online and restarts episodes from pre-contact states that the policy has reached.
On DexYCB and TACO, \method outperforms existing methods on three dexterous hands, and on ACE-Data-0 it remains robust as the reference quality decreases. It trains each policy in about half an hour on a single GPU.
\end{abstract}

\addtocontents{toc}{\protect\tocpart{Main Paper}}
\section{Introduction}
\label{sec:intro}


Dexterous manipulation is a key capability for general-purpose robots~\cite{openai2020inhand,akkaya2019rubik,chen2023visualdexterity,qi2022hora}.
Dexterous data mainly come from teleoperation and human videos.
Teleoperation requires operator time and a robot setup~\cite{handa2020dexpilot,qin2023anyteleop,cheng2024opentv}.
Human videos are much cheaper and have been widely used for robot learning~\cite{kareer2024egomimic,hoque2026egodex,yang2025egovla,luo2025beingh0}.
Reconstructed human demonstrations can guide reinforcement learning (RL) in simulation to learn executable dexterous skills~\cite{qin2022dexmv,chen2025vividex,ren2026c2dex}.
In reference-tracking approaches, estimated hand and object poses~\cite{pavlakos2024hamer,labbe2022megapose} form a motion reference that guides policy learning.
Learning from a single demonstration video in this way is an efficient and promising direction.


However, learning from a single video faces a key challenge: the estimated hand and object poses are inevitably noisy.
Occlusion and depth ambiguity introduce errors, especially when the hand covers the object.
Scaling per-video learning to large video collections calls for algorithms that remain robust to residual estimation errors.
Existing methods largely focus on reference quality and motion tracking.
Methods built on motion capture~\cite{li2025maniptrans,mandi2026dexmachina,liu2025dextrack,chen2024objdex} use captured trajectories to address the embodiment gap between human and robot hands.
Video-based methods improve reconstructed motion through contact consistency~\cite{ren2026c2dex}, physical constraints~\cite{chen2026v2pmanip,mao2026omnihoi}, or careful retargeting~\cite{paliwal2026doasido}.
Reference repair alone does not specify which tracking targets to trust before and after contact.
Some methods accommodate imperfect references with force-closure rewards~\cite{zhu2026chord} or backward curricula over physically valid reset states~\cite{qiu2026gen2dex}.
We focus on how reference errors affect learning at different stages of the interaction.
This raises a question: \textit{how can a policy learn dexterous skills reliably from a noisy reference}?

Our key observation is that different reference errors hinder grasp acquisition before contact and can break the grasp afterward, as shown in \cref{fig:teaser}(a).
We distinguish two types of reference errors.
The \emph{common-mode} error misplaces the whole hand and keeps its shape, such as a wrong rotation or depth of the hand.
The \emph{differential-mode} error changes the hand shape and the object motion, such as misplaced fingers or a wrong rotation of the object, as shown in \cref{fig:teaser}(b).
Before contact, the policy mainly has to overcome the common-mode error.
The whole hand is misplaced, so the policy has to search for the object and learns slowly, but a wrist correction can remove this error.
After contact, the differential-mode error largely determines whether the grasp succeeds, since a grasp depends on the fingers and the hand--object relation.
This error also grows considerably after contact, when the hand and the object occlude each other, and no wrist correction can remove it.
The usefulness of a noisy reference varies across its components and changes at contact.

Based on this observation, we present \method, a residual RL framework that learns from a noisy reference by deciding which part of it to trust, and when.
A tactile contact gate detects contact from fingertip forces, and three components build on it.
\textbf{(i)~Contact-gated reward trust} uses a different reward before and after contact to emphasize the information most useful at each stage.
Prior methods derive contact targets from reference geometry~\cite{li2025maniptrans,weng2025hdmi,xu2025intermimic}. For noisy video references, these targets can inherit pose errors, so we switch reward trust with the robot's own touch.
Before contact, the reward mainly follows the distance between the hand and the object in simulation.
After contact, it mainly follows the smoothed motion trend of the reference object.
\textbf{(ii)~Action-side bias correction} reduces the common-mode error in the action.
A residual policy assumes that the reference it corrects is roughly right, but the common-mode error biases the whole reference.
We give the wrist a larger correction range along the camera viewing ray, where this error is largest, and estimate the remaining bias online.
\textbf{(iii)~Pre-contact state replay} eases exploration at grasp acquisition, where most failures happen.
We restart episodes from feasible states the policy reached just before contact, giving it more opportunities to acquire a grasp and speeding up convergence.
\cref{fig:teaser}(c) shows visualizations with the Wuji, Inspire, and XHand hands.
Experiments on DexYCB~\cite{chao2021dexycb}, TACO~\cite{liu2024taco}, and ACE-Data-0~\cite{cao2026acedata0} show strong task performance and robustness to reference noise.
Training each policy in simulation takes about half an hour on a single RTX 4090 GPU.

Our contributions are:
\begin{itemize}
  \item To understand why noisy references fail, we systematically analyze hand--object errors in monocular references and identify how different errors affect RL before and after contact.
  \item To overcome these reference errors, we propose \method, which uses the robot's own touch to switch reward trust at contact, together with bias correction and pre-contact state replay.
  \item On DexYCB, TACO, and ACE-Data-0, \method improves robustness to reference noise with about half an hour of simulation training per policy on a single GPU, and supports real-world execution.
\end{itemize}

\section{Related Work}
\label{sec:related}

\begin{figure*}[t]
  \centering
  \includegraphics[width=\textwidth]{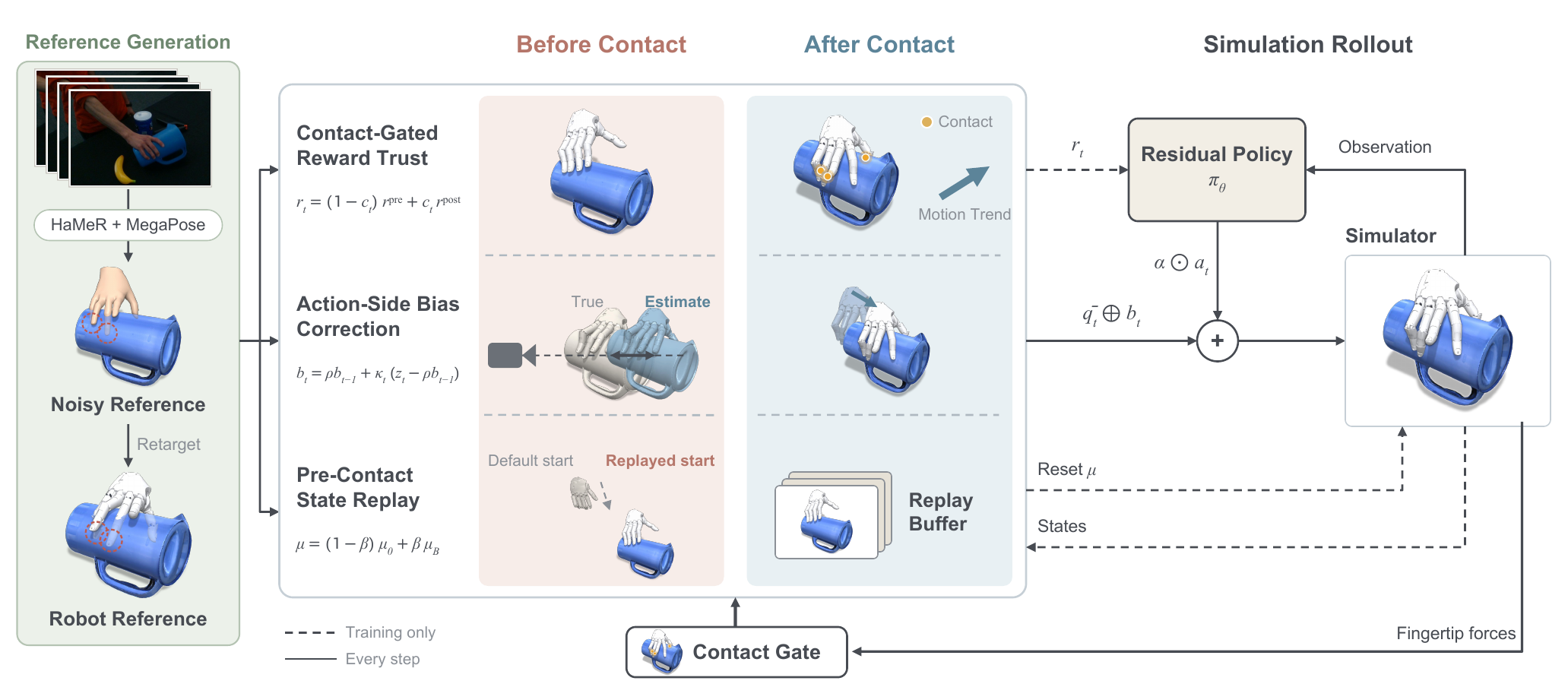}
  \caption{\textbf{Overview of \method.}
  \emph{Left:} monocular pose estimation and retargeting produce a noisy reference.
  \emph{Middle:} tactile contact gates reward trust, bias correction, and pre-contact state replay.
  \emph{Right:} the residual policy acts on the corrected reference; simulation provides rewards, contact forces, and replay states.}
  \label{fig:pipeline}
\end{figure*}

\paragraph{Dexterous manipulation from motion capture.}
Human demonstrations provide natural motion priors for dexterous manipulation.
Motion capture provides demonstrations of human hand--object interactions~\cite{taheri2020grab,fan2023arctic,zhan2024oakink2}.
Some methods retarget the human hand--object trajectory to a robot hand and track it with RL in simulation~\cite{li2025maniptrans,mandi2026dexmachina,feng2026regrind,liang2026contrack}, and CHORD~\cite{zhu2026chord} further uses the contact wrench space to compare human and robot contacts.
Others train controllers across multiple trajectories or objects~\cite{liu2025dextrack,chen2024objdex,sun2026donic}.
These methods mainly address the embodiment gap, motion tracking, and generalization.
Dedicated capture systems can provide detailed motion data; DexCap~\cite{wang2024dexcap}, for example, offers a portable and scalable setup.

\paragraph{Dexterous manipulation from human videos.}
Human videos are much easier to obtain and have become an important data source for robot learning.
Many works learn manipulation policies or action priors from egocentric videos~\cite{kareer2024egomimic,yang2025egovla,hoque2026egodex,luo2025beingh0,liu2025egozero,qiu2025hat,choi2026dexstitch,lee2026robotryon,shaw2022videodex,shi2025zeromimic} or third-person videos~\cite{lepert2025phantom}.
They mostly learn kinematic actions and often need robot data for co-training~\cite{kareer2024egomimic,punamiya2025egobridge}.
Closer to our work, methods recover hand--object motion or interaction structure from a video to guide RL in simulation~\cite{qin2022dexmv,chen2025vividex,singh2025hop,chen2026dexx,lee2026dexone2many}.
Recent video-to-robot pipelines use monocular videos~\cite{ren2026c2dex,chen2026v2pmanip,paliwal2026doasido,mao2026omnihoi,chen2026videomanip} or egocentric videos~\cite{niu2026egoaero,wang2026egomatrix,gao2026handmimicx,sun2026egocpt}.
To improve noisy monocular estimates, methods aggregate contacts in the object frame~\cite{ren2026c2dex}, refine trajectories with physics~\cite{chen2026v2pmanip,mao2026omnihoi}, or correct the hand position with depth~\cite{niu2026egoaero,gao2026handmimicx}.
For policy learning, residual errors in these motion priors remain a concern.
Some methods accommodate reference errors with force-closure rewards~\cite{zhu2026chord} or reverse curricula~\cite{qiu2026gen2dex}. We focus on how these errors affect learning before and after contact.

\paragraph{Physics-based motion imitation.}
Physics simulation provides natural constraints for imitating noisy motions.
For humans and humanoids, physics-based imitation is widely used to recover feasible motions from noisy estimates~\cite{shimada2020physcap,yuan2021simpoe,luo2023phc,allshire2025videomimic}.
DeepMimic~\cite{peng2018deepmimic} learns motion imitation with RL, and later work extends it to human-object interaction~\cite{wang2023physhoi,xu2025intermimic,luo2024omnigrasp,weng2025hdmi}.
RePHO~\cite{huang2026repho} targets highly noisy interaction reconstructions from monocular videos.
Reference-derived contact targets guide imitation~\cite{li2025maniptrans,xu2025intermimic,weng2025hdmi,zhu2026chord}, while Omnigrasp combines a preset phase schedule with simulated contact~\cite{luo2024omnigrasp}.
They take the initial states from reference frames~\cite{peng2018deepmimic,huang2026repho} or reset buffers~\cite{liang2026contrack,qiu2026gen2dex}.
Our tactile gate uses the robot's own touch to determine when to switch trust between reference components.

\section{Method}
\label{sec:method}

\method learns one policy per video from a noisy reference with residual RL.
As shown in \cref{fig:pipeline}, a tactile contact gate marks the transition from approach to grasp.
Contact-gated reward trust (\cref{sec:method_reward}) shifts the reward from approaching the object to following its motion.
Action-side bias correction (\cref{sec:method_bias}) adjusts the reference wrist pose with a larger residual range along the viewing ray and an online bias estimate.
Pre-contact state replay (\cref{sec:method_replay}) restarts episodes from states the policy reached near the object to ease grasp exploration.

\subsection{Problem Setup and Reference Errors}
\label{sec:method_setup}

Given a noisy reference, \method computes the robot target from two quantities: a wrist bias $\mathbf{b}_t$ estimated online, and a residual action $\mathbf{a}_t$ learned with RL.
We first define them, and then the two types of reference errors they must handle.

\paragraph{Residual RL on a reference.}
The left part of \cref{fig:pipeline} shows reference generation from a monocular RGB video.
We estimate the hand pose with HaMeR~\cite{pavlakos2024hamer} and the object pose with MegaPose~\cite{labbe2022megapose}, and retarget the hand to the robot.
This gives a reference $\{\bar{\mathbf{q}}_t, \bar{\mathbf{T}}^o_t\}_{t=0}^{T-1}$, where $\bar{\mathbf{q}}_t$ contains the wrist pose and the finger joints of the robot hand, and $\bar{\mathbf{T}}^o_t$ is the object pose.
A bar denotes reference quantities, and the CAD model of the object is assumed to be known.
We train one policy $\pi_\theta$ per video with PPO~\cite{schulman2017ppo} in simulation, and a PD controller tracks the target
\begin{equation}
  \mathbf{q}^{\mathrm{tgt}}_t = \underbrace{\bar{\mathbf{q}}_t \oplus \mathbf{b}_t}_{\text{action base}} \oplus \underbrace{\boldsymbol{\alpha} \odot \mathbf{a}_t}_{\text{residual}} ,
  \label{eq:action}
\end{equation}
where $\mathbf{b}_t=(\mathbf{b}^p_t,\mathbf{b}^r_t)$ corrects slow wrist position and orientation offsets, while the policy output $\mathbf{a}_t$ adjusts the wrist and fingers at each step.
The bias is estimated separately from the policy and starts from zero at the first reference frame (\cref{sec:method_bias}).
The fixed scales $\boldsymbol{\alpha}$ set the wrist and finger residual ranges, and $\odot$ denotes element-wise multiplication.
The operator $\oplus$ adds the wrist position and the finger joints, and composes rotations for the wrist orientation.
The actor observes proprioception, the reference, and the fingertip contact forces.
The task is to lift the object and carry it along the reference.

\paragraph{Common-mode and differential-mode errors.}
Let $\bar{\mathbf{x}}_{t,j}$ be the reference keypoints at frame $t$, on the hand joints and the object surface, and let $\mathbf{x}_{t,j}$ be their ground truth.
For the hand ($m = h$) and the object ($m = o$), we fit the rigid error $\mathbf{E}^m_t \in SE(3)$ that maps the ground truth to the reference, and the finger error is what remains on the hand:
\begin{equation}
\begin{aligned}
  \mathbf{E}^m_t &= \arg\min_{\mathbf{E} \in SE(3)} \sum_{j \in m} \left\| \bar{\mathbf{x}}_{t,j} - \mathbf{E}\,\mathbf{x}_{t,j} \right\|^2 , \\
  \mathbf{e}^{f}_{t,j} &= \bar{\mathbf{x}}_{t,j} - \mathbf{E}^h_t\, \mathbf{x}_{t,j} ,
\end{aligned}
  \label{eq:cmdm}
\end{equation}
where $j \in m$ runs over the keypoints of body $m$, and $\mathbf{e}^{f}_{t,j}$ is defined on the finger joints.
This gives three errors: the rigid error $\mathbf{E}^h_t$ of the whole hand, the non-rigid finger error $\mathbf{e}^{f}_t$, and the object error $\mathbf{E}^o_t$.
The definitions apply at every frame, both before and after contact.
\Cref{eq:cmdm} requires ground truth and is used only for offline analysis (\cref{sec:exp_error}); it is not computed during policy learning.
The \emph{common-mode error} is $\mathbf{E}^h_t$, a wrong translation, mostly in depth, or a wrong rotation shared by the palm and all fingers.
The hand retains its shape but is displaced relative to the object, shifting the approach away from the object.
A wrist correction can remove this error.
The \emph{differential-mode error} consists of $\mathbf{e}^{f}_t$ and $\mathbf{E}^o_t$.
The finger error changes the hand shape, and the object error changes the object motion that the policy should reproduce.
These errors require corrections to finger articulation and object-motion guidance.

Both error types can occur throughout an episode, but their effects on learning differ across contact.
Before contact, it is the common-mode error, since the policy has to search for the object and learns slowly.
After contact, it is the differential-mode error, since a grasp depends on the fingers and the hand--object relation, and even a small error can break it.

\subsection{Contact-Gated Reward Trust}
\label{sec:method_reward}

We guide the learned residual $\mathbf{a}_t$ with contact-dependent reward trust: approach before contact, and object motion afterward.
The first row of the middle part of \cref{fig:pipeline} shows this switch, driven by a tactile contact gate.

\paragraph{Tactile contact gate.}
Let $f^i_t$ be the contact force between fingertip $i$ and the object, with $i=1$ for the thumb, counted only when the fingertip is close to the object surface.
The gate opens when the thumb and two other fingers press on the object:
\begin{equation}
  c_t = \max\left(c_{t-1},\ \mathbf{1}\left[\min\left(f^1_t, f^{(2)}_t\right) \geq f_0\right]\right),
  \label{eq:gate}
\end{equation}
where $f^{(2)}_t$ is the second-largest force among the four non-thumb fingers, and $f_0$ is the force threshold.
The binary gate $c_t$ starts closed and stays open once the indicator $\mathbf{1}[\cdot]$ becomes one.
Fingertip forces drive the gate, aligning reward switching with the robot's contact state.

\paragraph{Reward with stage-dependent trust.}
We scale each reference-tracking term $r^k_t$ with a trust weight $\tau_k(c_t)$ and add a stage reward for each stage:
\begin{equation}
\begin{split}
  r_t = {} & \sum_k w_k\, \tau_k(c_t)\, r^k_t + (1 - c_t)\, r^{\mathrm{pre}}_t \\
  & + c_t\, r^{\mathrm{post}}_t + r^{\mathrm{con}}_t + r^{\mathrm{reg}}_t + r^{\mathrm{aux}}_t ,
\end{split}
  \label{eq:reward}
\end{equation}
where $r^k_t$ is an exponential tracking-error kernel, weighted by a fixed base weight $w_k$ and contact-dependent trust $\tau_k(c_t)$.
The stage rewards $r^{\mathrm{pre}}_t$ and $r^{\mathrm{post}}_t$ guide approach and carrying, respectively.
The remaining terms reward contact ($r^{\mathrm{con}}_t$), regularize actions ($r^{\mathrm{reg}}_t$), and provide auxiliary guidance ($r^{\mathrm{aux}}_t$).
The auxiliary rewards are the relative motion trend reward and the early-termination penalty.
The tracking terms $r^k_t$ cover wrist pose, object position, and object linear and angular velocities.
Their forms stay fixed, and $\tau_k(c_t)$ sets their stage-dependent contribution.
Before contact, wrist terms have $\tau_k=1$ but small $w_k$, giving a weak motion prior; object terms have $\tau_k=0$.
After contact, object linear and angular velocities receive trust 1 and 0.8, respectively, while wrist and object position terms receive 0.1.
Object rotation is guided by the smoothed reference angular velocity.
The contact reward $r^{\mathrm{con}}_t$ guides the fingers by rewarding fingertip pressure on the object.
Together with residual finger actions, this reward encourages a stable grasp based on simulated contact.

\paragraph{Before contact.}
The stage reward $r^{\mathrm{pre}}_t$ uses simulated hand--object distances to guide grasp acquisition.
This geometric guidance supports approach despite a displaced reference hand and a stationary reference object.
We measure the approach with the thumb and the two other fingertips closest to the object, matching the gate in \cref{eq:gate}.
For each of these two fingertips, we take the larger of its distance and the thumb distance to the object surface, and $d_t$ is the average of the two values.
The main approach terms are
\begin{equation}
  r^{\mathrm{pre,main}}_t = -\phi\!\left(\frac{d_t}{\ell}\right) + \lambda\, \frac{d_{t-1} - d_t}{\sigma} ,
  \label{eq:pre}
\end{equation}
where $\ell$ is the object radius, $\lambda$ is a weight, $\sigma$ is a length scale, and $\phi(x) = x$ for $x \leq x_0$ and $\phi(x) = x_0 + \log(1 + x - x_0)$ otherwise, with a threshold $x_0$.
The first term pulls the fingers toward the surface and grows slowly when the hand is far away, and the second term rewards each step that brings them closer.
The full $r^{\mathrm{pre}}_t$ also includes a fingertip smoothness penalty; the overall scale is omitted here.

\paragraph{After contact.}
Once the gate opens, the reward follows the motion of the reference object, measured on the simulated object.
The pose of the reference object jitters from frame to frame, especially its rotation, and frame-wise velocity targets make the wrist and the object shake.
We thus smooth the reference object trajectory with a centered temporal window and compute the linear and angular velocity targets from it.
These targets enter $r^k_t$ in \cref{eq:reward}, with full trust for linear velocity and slightly lower trust for angular velocity.
The main terms of $r^{\mathrm{post}}_t$ reward motion along the smoothed reference direction and upward displacement:
\begin{equation}
  r^{\mathrm{post,main}}_t = \bar{\mathbf{u}}_t^{\top} \Delta\mathbf{p}^o_t + \mathbf{e}_z^{\top} \Delta\mathbf{p}^o_t ,
  \label{eq:post}
\end{equation}
where $\mathbf{p}^o_t$ is the position of the simulated object, $\Delta\mathbf{p}^o_t = \mathbf{p}^o_t - \mathbf{p}^o_{t-1}$ is its displacement in one step, $\bar{\mathbf{u}}_t$ is the unit direction of the smoothed reference object motion, and $\mathbf{e}_z$ is the unit vector pointing up.
Each term is scaled and clipped, which we omit for brevity.
The two terms reward carrying along the reference direction and lifting.
The full $r^{\mathrm{post}}_t$ also includes accumulated displacement and lift, drop and contact-loss penalties, and pose retention.

\subsection{Action-Side Bias Correction}
\label{sec:method_bias}

We correct common-mode wrist error on two time scales: $\mathbf{b}_t$ absorbs the slow offset, while $\mathbf{a}_t$ provides step-wise adjustments.
The bias shifts the action base before the residual is applied (\cref{eq:action}; second row of \cref{fig:pipeline}).
We enlarge the wrist residual range along the viewing ray to accommodate depth errors.

\paragraph{Residual along the viewing ray.}
The common-mode error lies mainly along the camera viewing ray, since depth is the least reliable direction of a monocular estimate.
Let $\mathbf{v}_t$ be the unit vector from the camera center to the reference wrist.
For the wrist translation, we replace the corresponding part of $\boldsymbol{\alpha} \odot \mathbf{a}_t$ in \cref{eq:action} with
\begin{equation}
  \boldsymbol{\delta}^{p}_t = \alpha_{\parallel}\, \mathbf{v}_t \mathbf{v}_t^{\top} \mathbf{a}^{p}_t + \alpha_{\perp} \left(\mathbf{I} - \mathbf{v}_t \mathbf{v}_t^{\top}\right) \mathbf{a}^{p}_t ,
  \label{eq:ray}
\end{equation}
where $\mathbf{a}^{p}_t$ is the policy's wrist translation output and $\boldsymbol{\delta}^{p}_t$ is its scaled residual.
The ranges $\alpha_{\parallel}>\alpha_{\perp}$ apply along and orthogonal to the ray; $\mathbf{I}$ is the identity matrix.
The policy can thus correct a large depth error with a small range in the other directions.

\paragraph{Estimated bias.}
Since the residual range is bounded, we absorb the slow wrist offset into the bias $\mathbf{b}_t$.
Let $\mathbf{z}_t = \mathbf{p}^{w}_t - \bar{\mathbf{p}}^{w}_t$ be the offset between the simulated and the reference wrist positions.
After contact, the grasp constrains the simulated hand, so the slow part of $\mathbf{z}_t$ measures a sustained deviation from the reference wrist.
We treat each dimension of the offset as a slowly drifting state and estimate the translation bias $\mathbf{b}^p_t$ with a Kalman filter applied to each dimension:
\begin{equation}
  \mathbf{b}^p_t = \rho\, \mathbf{b}^p_{t-1} + \kappa_t \left(\mathbf{z}_t - \rho\, \mathbf{b}^p_{t-1}\right) ,
  \label{eq:bias}
\end{equation}
where $\rho < 1$ is a decay and $\kappa_t$ is the gain.
The gain is $\kappa_t=P^{-}_t/(P^{-}_t+R_t)$.
The predicted and updated variances are $P^{-}_t=\rho^2P_{t-1}+Q$ and $P_t=(1-\kappa_t)P^{-}_t$.
Here $Q$ and $R_t$ are the drift and measurement-noise variances, respectively.
All dimensions share $Q$ and $R_t$, and thus share the gain $\kappa_t$.
We update the action-base bias at each control step; $\kappa_t$ approaches 0.06 after contact.
Before contact, we approximate the reference object by a spherical shell and use the gap from the fingertip centroid to this shell as the innovation, with a ten times larger $R_t$.
The small gain and the decay keep $\mathbf{b}^p_t$ bounded, so it follows the slow offset and ignores the fast motion of the policy.
The rotation bias $\mathbf{b}^r_t$ uses rotation composition on $SO(3)$, with fingertip geometry before contact and wrist offsets afterward.

\subsection{Pre-Contact State Replay}
\label{sec:method_replay}

With the reward and the action corrected, the remaining difficulty is exploration at grasp acquisition, where the hand reaches the object but fails to form a stable grasp.
As shown in the third row of the middle part of \cref{fig:pipeline}, we restart part of the episodes from pre-contact states that the policy itself has reached.

Reference state initialization~\cite{peng2018deepmimic} starts episodes from reference frames, which are often infeasible for a noisy reference.
We thus take the initial states from the rollouts of the policy, and use them only as initial states.
Each environment keeps one state from its own rollouts.
The state must lie before contact ($c_t = 0$), with fingertip forces below $f_0$, the nearest fingertip close to the object surface, and the object resting still.
Among such states, we keep the one closest to the object.
We also store its bias $\mathbf{b}_t$ and restore it when an episode restarts from this state.
We denote the stored states by $\mathcal{B}$ and sample the initial state of each episode from $\mu = (1 - \beta)\, \mu_0 + \beta\, \mu_{\mathcal{B}}$, where $\mu_0$ starts from the first frame of the reference, $\mu_{\mathcal{B}}$ samples from $\mathcal{B}$, and $\beta$ is the replay probability.
We anneal $\beta$ to zero during training, and evaluation always starts from the first frame.
The stored states preserve hand--object configurations already reached in simulation.
Restarting near the object reduces repeated approach steps, giving the policy more grasp attempts within the same training budget.

\section{Experiments}
\label{sec:exp}

\newcommand{\cnt}[1]{\hspace{1pt}{\scriptsize\color{gray}(#1)}}
\begin{table}[t!]
  \centering
  \caption{\textbf{Success rates (\%) on DexYCB~\cite{chao2021dexycb} and TACO~\cite{liu2024taco}.}
  Parentheses give successful sequence counts.
  RGB-video results are from C2Dex~\cite{ren2026c2dex}.}
  \label{tab:main}
  \small
  \setlength{\tabcolsep}{4pt}
  \begin{tabular}{@{}llcc@{}}
    \toprule
    Method & Hand & DexYCB & TACO \\
    \midrule
    \rowcolor{tablevideo} \multicolumn{4}{@{}l@{}}{\textbf{RGB video input}} \\
    DexImit~\cite{mu2026deximit} & Inspire & 11.1\cnt{5/45} & \phantom{0}0.0\cnt{0/30} \\
    Do As I Do~\cite{paliwal2026doasido} & Inspire & 17.8\cnt{8/45} & 10.0\cnt{3/30} \\
    C2Dex~\cite{ren2026c2dex} & Inspire & 57.8\cnt{26/45} & 26.7\cnt{8/30} \\
    \midrule
    \rowcolor{tablegt} \multicolumn{4}{@{}l@{}}{\textbf{GT hand--object trajectories input}} \\
    REGRIND~\cite{feng2026regrind} & XHand & 51.1\cnt{23/45} & 30.0\cnt{9/30} \\
    DexMachina~\cite{mandi2026dexmachina} & XHand & 60.0\cnt{27/45} & 40.0\cnt{12/30} \\
    ViViDex~\cite{chen2025vividex} & Adroit & 33.3\cnt{15/45} & 23.3\cnt{7/30} \\
    CHORD~\cite{zhu2026chord} & Sharpa & 80.0\cnt{36/45} & 43.3\cnt{13/30} \\
    ConTrack~\cite{liang2026contrack} & XHand & 68.9\cnt{31/45} & 46.7\cnt{14/30} \\
    SPIDER~\cite{pan2026spider} & XHand & 48.9\cnt{22/45} & 30.0\cnt{9/30} \\
    \midrule
    \rowcolor{tableestimated} \multicolumn{4}{@{}l@{}}{\textbf{Estimated hand--object trajectories input}} \\
    REGRIND~\cite{feng2026regrind} & Wuji & \phantom{0}4.4\cnt{2/45} & \phantom{0}3.3\cnt{1/30} \\
    DexMachina~\cite{mandi2026dexmachina} & XHand & 22.2\cnt{10/45} & 10.0\cnt{3/30} \\
    ViViDex~\cite{chen2025vividex} & Adroit & \phantom{0}0.0\cnt{0/45} & \phantom{0}3.3\cnt{1/30} \\
    CHORD~\cite{zhu2026chord} & Sharpa & 44.4\cnt{20/45} & 23.3\cnt{7/30} \\
    ConTrack~\cite{liang2026contrack} & XHand & 26.7\cnt{12/45} & 23.3\cnt{7/30} \\
    SPIDER~\cite{pan2026spider} & XHand & 22.2\cnt{10/45} & 13.3\cnt{4/30} \\
    \addlinespace[2pt]
    \multirow{3}{*}{\textbf{\method (ours)}} & Inspire & 82.2\cnt{37/45} & 50.0\cnt{15/30} \\
     & Wuji & 82.2\cnt{37/45} & 46.7\cnt{14/30} \\
     & XHand & 80.0\cnt{36/45} & 43.3\cnt{13/30} \\
    \bottomrule
  \end{tabular}
\end{table}
We first evaluate task success and training efficiency across datasets and hands in \cref{sec:exp_main}.
We then test robustness to reconstruction noise and analyze reference errors in \cref{sec:exp_robustness}.
Component ablations isolate each design's contribution in \cref{sec:exp_ablation}, followed by real-world validation in \cref{sec:exp_real}.

\subsection{Experimental Setup}
\label{sec:exp_setup}

\paragraph{Datasets and hands.}
We evaluate on 45 DexYCB~\cite{chao2021dexycb} and 30 TACO~\cite{liu2024taco} sequences, following C2Dex~\cite{ren2026c2dex}, with the Wuji, XHand, and Inspire hands.
References are estimated from a single view using HaMeR~\cite{pavlakos2024hamer} and MegaPose~\cite{labbe2022megapose}.
We also compare with REGRIND~\cite{feng2026regrind} on ACE-Data-0~\cite{cao2026acedata0} using references constructed from different numbers of camera views.
Dataset and reference details are in Appendix~\ref{sec:supp_data}.

\paragraph{Metrics.}
For DexYCB~\cite{chao2021dexycb} and TACO~\cite{liu2024taco}, we use the relaxed criterion of C2Dex~\cite{ren2026c2dex}: object position and orientation errors against ground truth must be at most 0.10\,m and 1.00\,rad.
Invalid or incomplete trajectories count as failures.
Each policy is evaluated once from the first frame with replay disabled.
We also report training time per task.

\paragraph{Baselines.}
\cref{tab:main} separates RGB-video methods from trajectory-input methods evaluated with GT or estimated hand--object references.
RGB-video results are taken from C2Dex~\cite{ren2026c2dex} and include each method's reconstruction and retargeting.
Evaluation and baseline details are in Appendix~\ref{sec:supp_eval}.

\paragraph{Implementation.}
We train each policy with PPO~\cite{schulman2017ppo} for 300 iterations using 6144 parallel environments and 24 control steps per environment per iteration.
The policy runs at 30\,Hz in Isaac Lab~2.3 on Isaac Sim~5.1.
Method parameters are shared across hands.
Architecture, hyperparameters, and hand-specific settings are in Appendix~\ref{sec:supp_impl}.

\begin{figure}[t]
  \centering
  \includegraphics[width=\columnwidth]{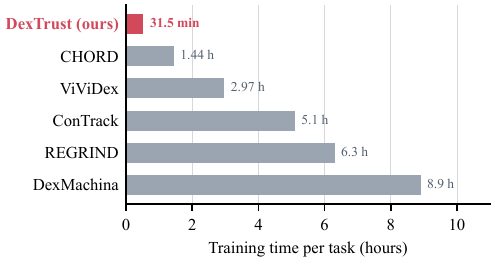}
  \caption{\textbf{Training time per task.}
  All methods are trained on a single RTX 4090 GPU.}
  \label{fig:train_time}
\end{figure}

\begin{table}[t]
  \centering
  \caption{\textbf{Reference quality on ACE-Data-0~\cite{cao2026acedata0}.}
  Success rates (\%) with Wuji. K is the number of camera views; Avg. averages the seven settings.}
  \label{tab:ace}
  \small
  \setlength{\tabcolsep}{1.1pt}
  \begin{tabular}{@{}l@{\hspace{4pt}}lrrrrrrrr@{}}
    \toprule
    Task & Method & K1 & K2 & K3 & K4 & K5 & K6 & K8 & Avg. \\
    \midrule
    \rowcolor{black!6}
    \cellcolor{white}\multirow{2}{*}{Knife} & \textbf{\method} & 94.5 & 97.7 & 98.4 & 99.2 & 93.8 & 95.3 & 100 & 97.0 \\
     & REGRIND~\cite{feng2026regrind} & 0 & 0 & 0 & 14.1 & 56.3 & 100 & 99.2 & 38.5 \\
    \midrule
    \rowcolor{black!6}
    \cellcolor{white}\multirow{2}{*}{\shortstack[l]{White\\bottle}} & \textbf{\method} & 57.0 & 76.6 & 100 & 100 & 100 & 100 & 100 & 90.5 \\
     & REGRIND~\cite{feng2026regrind} & 0 & 0 & 0 & 0 & 23.4 & 96.1 & 98.4 & 31.1 \\
    \midrule
    \rowcolor{black!6}
    \cellcolor{white}\multirow{2}{*}{Kettle} & \textbf{\method} & 89.8 & 80.5 & 80.5 & 81.3 & 74.2 & 82.0 & 99.2 & 83.9 \\
     & REGRIND~\cite{feng2026regrind} & 0 & 0 & 12.5 & 34.4 & 75.0 & 75.0 & 99.2 & 42.3 \\
    \bottomrule
  \end{tabular}
\end{table}

\subsection{Learning from Noisy References}
\label{sec:exp_main}

\method learns effective manipulation policies across both datasets and all three hands, with short per-task training.
We assess both execution success and the cost of learning each skill from a video.

\paragraph{Task success.}
As shown in \cref{tab:main}, \method achieves higher success than the reported baselines under estimated-trajectory input.
Across the three hands, success is 80.0--82.2\% on DexYCB and 43.3--50.0\% on TACO.
On DexYCB, Wuji reaches 82.2\%, versus 4.4\% for REGRIND.
XHand reaches 80.0\%, versus 26.7\% for ConTrack and 22.2\% for DexMachina and SPIDER.
In the RGB-video group, C2Dex's full pipeline reaches 57.8\% on DexYCB and 26.7\% on TACO with Inspire, compared with 82.2\% and 50.0\% for \method.

\begin{figure}[!t]
  \centering
  \includegraphics[width=\columnwidth]{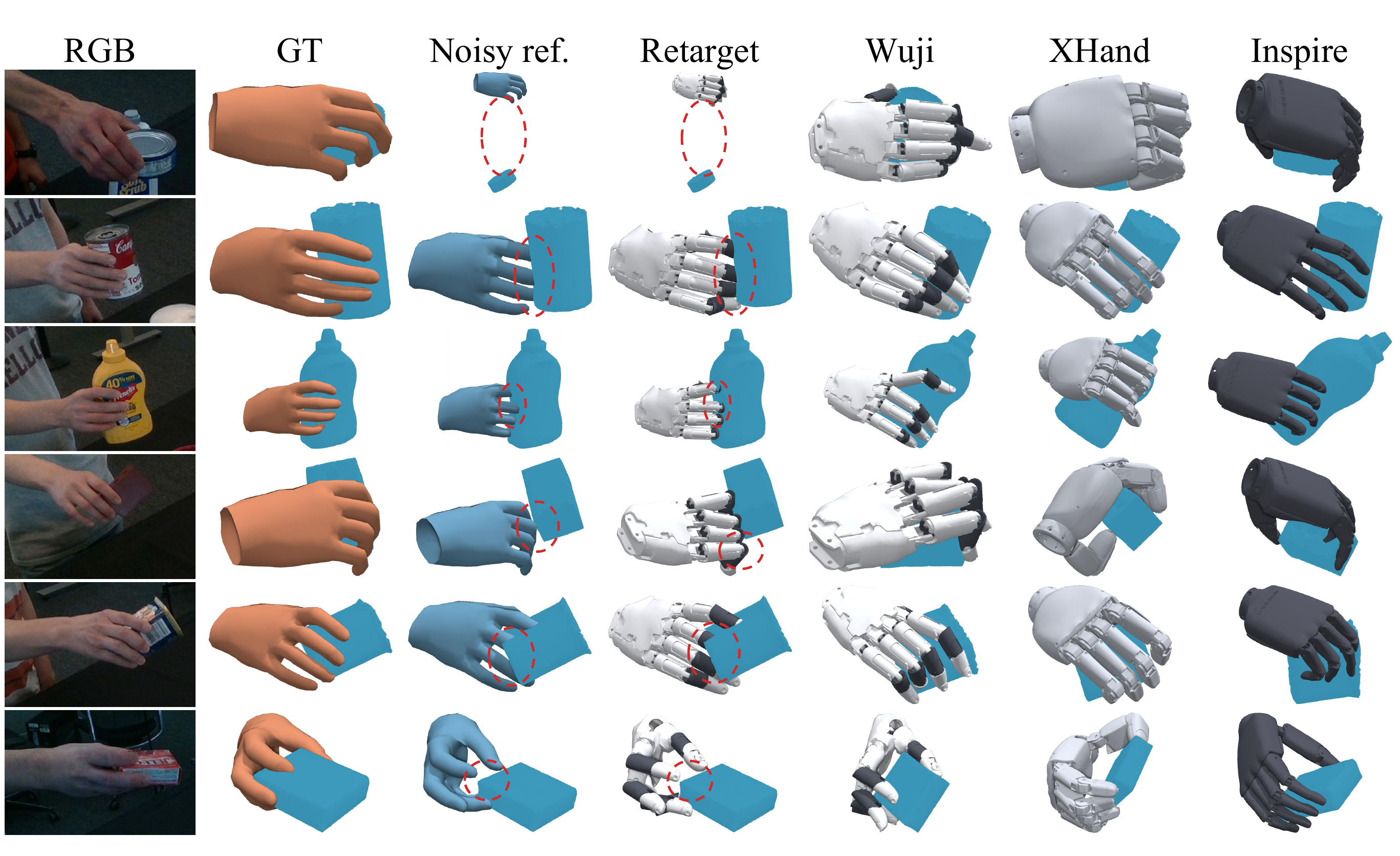}
  \caption{\textbf{Qualitative results.}
  Successful final-frame grasps. Circles mark reference errors; meshes within each row share a viewing direction.}
  \label{fig:qualitative}
\end{figure}

\Cref{fig:qualitative} compares GT, noisy human references, and their retargeted robot poses with recorded rollouts.
Red dashed circles highlight hand--object gaps and misalignment in the noisy references.
Additional examples are in Appendix~\ref{sec:supp_qualitative}.

\paragraph{Training efficiency.}
\method has the lowest per-task training time among the compared RL methods.
As shown in \cref{fig:train_time}, it trains a policy in 31.5 minutes on a single RTX 4090 GPU.
The other per-task RL methods take 1.4--8.9 hours on the same GPU.
Since each video requires a separate policy, this reduction lowers the cost of learning additional tasks.

\begin{table}[t]
  \centering
  \caption{\textbf{Ablation of the components.}
  Success rates (\%) on 45 DexYCB~\cite{chao2021dexycb} tasks with the Wuji hand. Invalid runs count as failures.}
  \label{tab:ablation}
  \small
  \begin{tabular}{@{}lc@{}}
    \toprule
    Variant & DexYCB \\
    \midrule
    w/o contact-gated reward trust & 62.2\cnt{28/45} \\
    w/o viewing-ray expansion & 64.4\cnt{29/45} \\
    w/o estimated bias & 64.4\cnt{29/45} \\
    w/o pre-contact state replay & 77.8\cnt{35/45} \\
    \midrule
    \textbf{\method (full)} & \textbf{82.2}\cnt{37/45} \\
    \bottomrule
  \end{tabular}
\end{table}

\begin{table}[t]
  \centering
  \caption{\textbf{Real-world results.}
  Number of successful trials out of 10 for each task.}
  \label{tab:real}
  \scriptsize
  \setlength{\tabcolsep}{2pt}
  \resizebox{\columnwidth}{!}{%
    \begin{tabular}{@{}lc@{\hspace{0.5em}}lc@{}}
      \toprule
      Task & Success & Task & Success \\
      \midrule
      Clean Shoes & 9 & Iron Clothes & 8 \\
      Put Fruit in Bag & 9 & Pour Water & 7 \\
      Place Ball in Basket & 9 & Fill Cup from Dispenser & 7 \\
      Place Bowl on Plate & 9 & Stack Blocks & 5 \\
      Water Plants & 8 & Cut Tofu & 5 \\
      \bottomrule
    \end{tabular}%
  }
\end{table}

\begin{figure}[t]
  \centering
  \includegraphics[width=0.92\columnwidth]{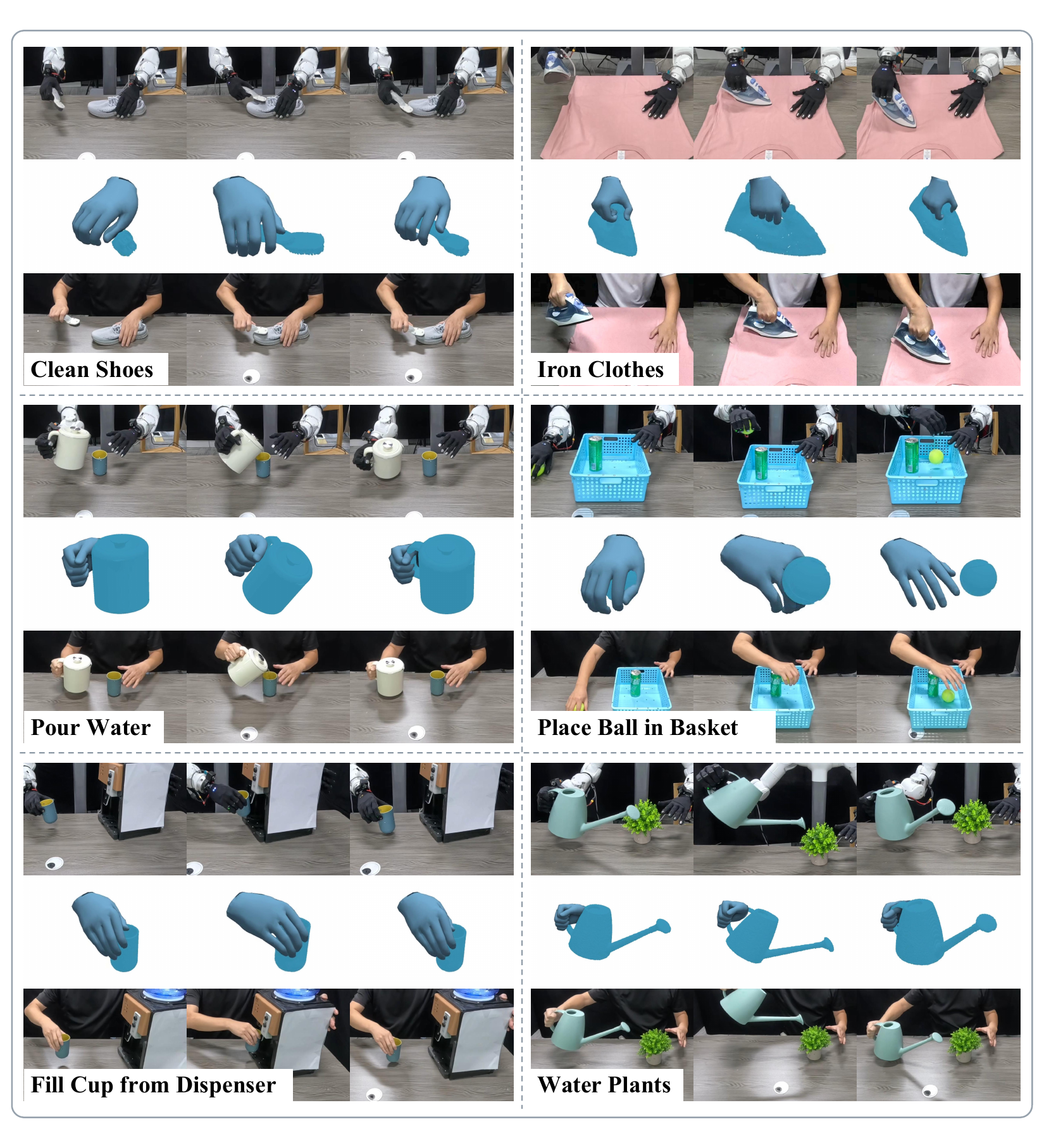}
  \caption{\textbf{Real-world executions.}
  Panels show robot execution (top), reference (middle), and human demonstration (bottom).
  In reading order: shoe cleaning, ironing, pouring water, ball placement, filling a cup from a dispenser, and watering plants.}
  \label{fig:real}
\end{figure}

\subsection{Robustness to Reference Noise}
\label{sec:exp_robustness}
\label{sec:exp_error}

We assess robustness across reference qualities and error types.
We use ACE-Data-0 to compare different reconstructions of the same interaction, and DexYCB to examine the errors that the policy encounters.

\paragraph{Noise in real recordings.}
To test robustness to noise in real recordings, we use ACE-Data-0~\cite{cao2026acedata0}, which provides multi-view recordings and OptiTrack object trajectories.
We select knife motion, bottle translation, and kettle lifting, and vary the number of reconstruction views while keeping each task fixed.
The policies are evaluated in simulation with a right Wuji hand.
As shown in \cref{tab:ace}, \method retains high success as the reference changes from eight views (K8) to a noisier monocular estimate (K1).
Averaged over the three tasks, success decreases from 99.7\% to 80.5\%, whereas REGRIND drops from 99.0\% to zero.
The bottle task shows the largest decrease, but \method remains more robust across reference qualities.
Reference construction and evaluation details are in Appendices~\ref{sec:supp_ace} and~\ref{sec:supp_ace_exp}.

\begin{figure*}[t]
  \centering
  \includegraphics[trim=0 4bp 0 4bp,clip,width=\textwidth]{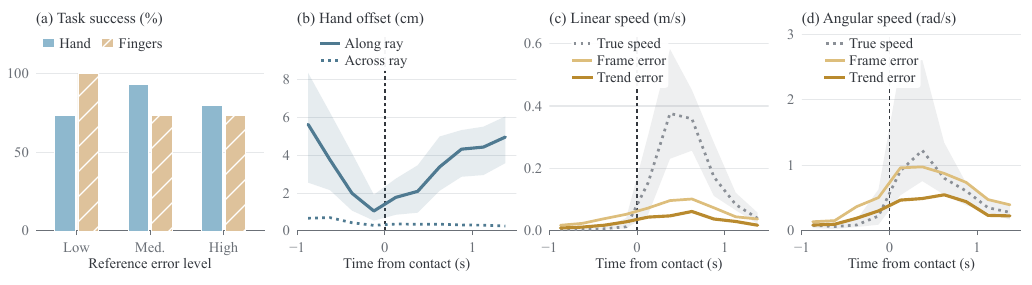}
  \caption{\textbf{Reference errors and task outcomes on DexYCB~\cite{chao2021dexycb}.}
  (a)~Success by reference error level.
  (b)~Hand offset along and across the viewing ray.
  (c,d)~Object linear- and angular-velocity errors before and after smoothing, with the true speeds.
  Curves show medians; shading indicates interquartile ranges.}
  \label{fig:noise}
\end{figure*}

\paragraph{Success across reference errors.}
\method tolerates substantial hand rigid error, while larger finger residuals are associated with lower success.
In \cref{fig:noise}(a), the 45 Wuji tasks are independently grouped by mean hand rigid error or finger residual error, with 15 tasks per group.
Success is 80.0\% in the high rigid-error group.
It is 100\% in the low finger-residual group and 73.3\% in both higher groups.
The two groupings contain different task subsets, so this is an association across tasks rather than a controlled noise sweep.
The distinction is consistent with correcting hand placement at the wrist while avoiding strict tracking of noisy finger poses after contact.

\paragraph{Common-mode error.}
The hand offset is mainly along the viewing ray and remains substantial after contact.
Panels (b--d) of \cref{fig:noise} use 42 DexYCB sequences with observed ground-truth contact, aligned at contact onset, with 21--42 sequences per time bin.
The following stage statistics are medians over sequences.
The hand offset along the viewing ray is 3.7\,cm before contact and 4.0\,cm after contact, compared with 0.6\,cm and 0.3\,cm across the ray.
Whole-hand rotation errors are 14.7$^\circ$ and 10.4$^\circ$, respectively.
The offset shrinks during approach and accumulates again as the hand carries the object (\cref{fig:noise}(b)).
After contact, its fluctuation within half a second is only 0.6\,cm.
This motivates the larger residual range along the viewing ray and the slowly varying bias estimate in \cref{sec:method_bias}.

\paragraph{Object error after contact.}
Smoothed object motion provides a cleaner tracking signal than frame-wise velocity after contact.
The object rotation error rises from 3.5$^\circ$ before contact to 6.4$^\circ$ afterward, and increases in 37 of these 42 sequences with GT contact.
For symmetric objects, we compare with the closest equivalent pose.
The error of per-frame angular velocity reaches 0.93\,rad/s, exceeding the true angular speed of 0.77\,rad/s.
The per-frame linear-velocity error is 0.09\,m/s, compared with a true speed of 0.28\,m/s.
As shown in \cref{fig:noise}(c,d), smoothed trend errors are lower than per-frame errors.
The trend error compares smoothed estimated motion with smoothed ground truth.
These results motivate tracking motion trends with greater trust on linear than angular velocity (\cref{sec:method_reward}).
Additional finger and pose diagnostics are in Appendix~\ref{sec:supp_analysis}.

\subsection{Ablation Study}
\label{sec:exp_ablation}

To isolate each component's role, we remove it under the same training budget on 45 DexYCB tasks with Wuji. As shown in \cref{tab:ablation}, every removal reduces success, most sharply for reward trust.

Without reward trust, success falls from 82.2\% to 62.2\%, the largest drop among the variants.
This supports contact-dependent tracking objectives that adapt reward trust across interaction stages.

Both parts of the wrist correction matter: success falls to 64.4\% without either viewing-ray expansion or the estimated bias.
They address different aspects of hand placement (\cref{sec:method_bias}).
The expansion permits larger depth corrections during approach, while the bias compensates for persistent wrist offsets.
Together, they allow local residual exploration around a wrist reference corrected for persistent error.
Without replay, success falls to 77.8\% within the 300-iteration budget.
This is consistent with its role in grasp exploration.
Appendix~\ref{sec:supp_lift_acquisition} complements these success rates with cumulative lift-acquisition curves, comparing lift timing and coverage across all component ablations.

\subsection{Real-World Experiments}
\label{sec:exp_real}

The learned policies also execute everyday tasks on a real robot.
We evaluate single-hand policies on a Tianji arm with a first-generation Wuji Hand across ten tasks (\cref{tab:real}).
With 10 trials per task, \method achieves 76\% success over 100 trials.
It succeeds in nine trials for shoe cleaning, fruit bagging, ball placement, and bowl placement, and in five trials for block stacking and tofu cutting.
The tasks span object placement, tool use, and interactions with liquids and deformable objects.
\Cref{fig:real} shows representative human demonstrations and robot executions.
Task definitions and hardware details are in Appendix~\ref{sec:supp_real}.

\section{Conclusion}
\label{sec:conclusion}

We presented \method, a residual RL framework that learns dexterous manipulation from the noisy reference of a monocular video.
We analyzed how the reference errors affect RL before and after contact: the common-mode error mainly slows down grasp acquisition, and the differential-mode error can easily break the grasp.
Based on this analysis, \method uses a tactile contact gate to switch the trust of the reward at contact, corrects the common-mode error at the wrist, and restarts episodes from pre-contact states that the policy has reached.
On DexYCB and TACO, \method outperforms existing methods on three dexterous hands, and on ACE-Data-0 it remains robust as the reference quality decreases. It trains each policy in about half an hour on a single GPU.
Real-world experiments also validate the learned policies on everyday manipulation tasks.

\section*{LLM Usage Statement}
\label{app:llm_usage}
\addcontentsline{toc}{section}{LLM Usage Statement}
We used OpenAI Codex and Anthropic Claude at the assist level to edit and refine author-produced manuscript prose, related work and citations, code implementation, and experimental analysis. No LLMs were used to generate figures, create datasets, or formulate core research ideas. The authors reviewed and verified all resulting text, code, equations, and reported metrics, and take full responsibility for all submitted content.
{
    \small
    \addcontentsline{toc}{section}{References}
    \bibliographystyle{ieeenat_fullname}
    \bibliography{main}

@article{openai2020inhand,
  title = {{Learning Dexterous In-Hand Manipulation}},
  author = {{OpenAI} and Marcin Andrychowicz and Bowen Baker and Maciek Chociej and Rafal Jozefowicz and Bob McGrew and Jakub Pachocki and Arthur Petron and Matthias Plappert and Glenn Powell and Alex Ray and Jonas Schneider and Szymon Sidor and Josh Tobin and Peter Welinder and Lilian Weng and Wojciech Zaremba},
  journal = {The International Journal of Robotics Research},
  year = {2020}
}

@article{akkaya2019rubik,
  title = {{Solving Rubik's Cube with a Robot Hand}},
  author = {{OpenAI} and Ilge Akkaya and Marcin Andrychowicz and Maciek Chociej and Mateusz Litwin and Bob McGrew and Arthur Petron and Alex Paino and Matthias Plappert and Glenn Powell and Raphael Ribas and Jonas Schneider and Nikolas Tezak and Jerry Tworek and Peter Welinder and Lilian Weng and Qiming Yuan and Wojciech Zaremba and Lei Zhang},
  journal = {arXiv preprint arXiv:1910.07113},
  year = {2019}
}

@article{chen2023visualdexterity,
  title = {{Visual Dexterity: In-Hand Reorientation of Novel and Complex Object Shapes}},
  author = {Tao Chen and Megha Tippur and Siyang Wu and Vikash Kumar and Edward Adelson and Pulkit Agrawal},
  journal = {Science Robotics},
  year = {2023}
}

@inproceedings{qi2022hora,
  title = {{In-Hand Object Rotation via Rapid Motor Adaptation}},
  author = {Haozhi Qi and Ashish Kumar and Roberto Calandra and Yi Ma and Jitendra Malik},
  booktitle = {Conference on Robot Learning (CoRL)},
  year = {2022}
}

@inproceedings{handa2020dexpilot,
  title = {{DexPilot: Vision Based Teleoperation of Dexterous Robotic Hand-Arm System}},
  author = {Ankur Handa and Karl {Van Wyk} and Wei Yang and Jacky Liang and Yu-Wei Chao and Qian Wan and Stan Birchfield and Nathan Ratliff and Dieter Fox},
  booktitle = {IEEE International Conference on Robotics and Automation (ICRA)},
  year = {2020}
}

@inproceedings{qin2023anyteleop,
  title = {{AnyTeleop: A General Vision-Based Dexterous Robot Arm-Hand Teleoperation System}},
  author = {Yuzhe Qin and Wei Yang and Binghao Huang and Karl {Van Wyk} and Hao Su and Xiaolong Wang and Yu-Wei Chao and Dieter Fox},
  booktitle = {Robotics: Science and Systems (RSS)},
  year = {2023}
}

@inproceedings{cheng2024opentv,
  title = {{Open-TeleVision: Teleoperation with Immersive Active Visual Feedback}},
  author = {Xuxin Cheng and Jialong Li and Shiqi Yang and Ge Yang and Xiaolong Wang},
  booktitle = {Conference on Robot Learning (CoRL)},
  year = {2024}
}

@inproceedings{wang2024dexcap,
  title = {{DexCap: Scalable and Portable Mocap Data Collection System for Dexterous Manipulation}},
  author = {Chen Wang and Haochen Shi and Weizhuo Wang and Ruohan Zhang and Li Fei-Fei and C. Karen Liu},
  booktitle = {Robotics: Science and Systems (RSS)},
  year = {2024}
}

@inproceedings{qin2022dexmv,
  title = {{DexMV: Imitation Learning for Dexterous Manipulation from Human Videos}},
  author = {Yuzhe Qin and Yueh-Hua Wu and Shaowei Liu and Hanwen Jiang and Ruihan Yang and Yang Fu and Xiaolong Wang},
  booktitle = {European Conference on Computer Vision (ECCV)},
  year = {2022}
}

@inproceedings{shaw2022videodex,
  title = {{VideoDex: Learning Dexterity from Internet Videos}},
  author = {Kenneth Shaw and Shikhar Bahl and Deepak Pathak},
  booktitle = {Conference on Robot Learning (CoRL)},
  year = {2022}
}

@inproceedings{chen2025vividex,
  title = {{ViViDex: Learning Vision-based Dexterous Manipulation from Human Videos}},
  author = {Zerui Chen and Shizhe Chen and Etienne Arlaud and Ivan Laptev and Cordelia Schmid},
  booktitle = {IEEE International Conference on Robotics and Automation (ICRA)},
  year = {2025}
}

@inproceedings{singh2025hop,
  title = {{Hand-Object Interaction Pretraining from Videos}},
  author = {Himanshu Gaurav Singh and Antonio Loquercio and Carmelo Sferrazza and Jane Wu and Haozhi Qi and Pieter Abbeel and Jitendra Malik},
  booktitle = {IEEE International Conference on Robotics and Automation (ICRA)},
  year = {2025}
}

@inproceedings{pavlakos2024hamer,
  title = {{Reconstructing Hands in 3D with Transformers}},
  author = {Georgios Pavlakos and Dandan Shan and Ilija Radosavovic and Angjoo Kanazawa and David Fouhey and Jitendra Malik},
  booktitle = {IEEE/CVF Conference on Computer Vision and Pattern Recognition (CVPR)},
  year = {2024}
}

@inproceedings{labbe2022megapose,
  title = {{MegaPose: 6D Pose Estimation of Novel Objects via Render \& Compare}},
  author = {Yann Labbé and Lucas Manuelli and Arsalan Mousavian and Stephen Tyree and Stan Birchfield and Jonathan Tremblay and Justin Carpentier and Mathieu Aubry and Dieter Fox and Josef Sivic},
  booktitle = {Conference on Robot Learning (CoRL)},
  year = {2022}
}

@inproceedings{li2025maniptrans,
  title = {{ManipTrans: Efficient Dexterous Bimanual Manipulation Transfer via Residual Learning}},
  author = {Kailin Li and Puhao Li and Tengyu Liu and Yuyang Li and Siyuan Huang},
  booktitle = {IEEE/CVF Conference on Computer Vision and Pattern Recognition (CVPR)},
  year = {2025}
}

@inproceedings{mandi2026dexmachina,
  title = {{DexMachina: Functional Retargeting for Bimanual Dexterous Manipulation}},
  author = {Zhao Mandi and Yifan Hou and Dieter Fox and Yashraj Narang and Ajay Mandlekar and Shuran Song},
  booktitle = {International Conference on Machine Learning (ICML)},
  year = {2026}
}

@article{feng2026regrind,
  title = {{A Minimalist Retargeting-Guided Reinforcement Learning Recipe for Dexterous Manipulation}},
  author = {Yunhai Feng and Natalie Leung and Jiaxuan Wang and Lujie Yang and Haozhi Qi and Preston Culbertson},
  journal = {arXiv preprint arXiv:2607.11874},
  year = {2026}
}

@inproceedings{taheri2020grab,
  title = {{GRAB: A Dataset of Whole-Body Human Grasping of Objects}},
  author = {Omid Taheri and Nima Ghorbani and Michael J. Black and Dimitrios Tzionas},
  booktitle = {European Conference on Computer Vision (ECCV)},
  year = {2020}
}

@inproceedings{fan2023arctic,
  title = {{ARCTIC: A Dataset for Dexterous Bimanual Hand-Object Manipulation}},
  author = {Zicong Fan and Omid Taheri and Dimitrios Tzionas and Muhammed Kocabas and Manuel Kaufmann and Michael J. Black and Otmar Hilliges},
  booktitle = {IEEE/CVF Conference on Computer Vision and Pattern Recognition (CVPR)},
  year = {2023}
}

@inproceedings{zhan2024oakink2,
  title = {{OAKINK2: A Dataset of Bimanual Hands-Object Manipulation in Complex Task Completion}},
  author = {Xinyu Zhan and Lixin Yang and Yifei Zhao and Kangrui Mao and Hanlin Xu and Zenan Lin and Kailin Li and Cewu Lu},
  booktitle = {IEEE/CVF Conference on Computer Vision and Pattern Recognition (CVPR)},
  year = {2024}
}

@inproceedings{liu2025dextrack,
  title = {{DexTrack: Towards Generalizable Neural Tracking Control for Dexterous Manipulation from Human References}},
  author = {Xueyi Liu and Jianibieke Adalibieke and Qianwei Han and Yuzhe Qin and Li Yi},
  booktitle = {International Conference on Learning Representations (ICLR)},
  year = {2025}
}

@inproceedings{chen2024objdex,
  title = {{Object-Centric Dexterous Manipulation from Human Motion Data}},
  author = {Yuanpei Chen and Chen Wang and Yaodong Yang and C. Karen Liu},
  booktitle = {Conference on Robot Learning (CoRL)},
  year = {2024}
}

@inproceedings{liang2026contrack,
  title = {{ConTrack: Constrained Hand Motion Tracking with Adaptive Trade-off Control}},
  author = {Yutong Liang and Quanquan Peng and Ri-Zhao Qiu and Xiaolong Wang},
  booktitle = {European Conference on Computer Vision (ECCV)},
  year = {2026}
}

@article{ren2026c2dex,
  title = {{C2Dex: Contact-Consistent Reconstruction and Retargeting for Dexterous Manipulation from Monocular Video}},
  author = {Jie Ren and Zhehao Jiang and Yinhong Yang and Haorui Jia and Han Jiang and Ben Li and Yao Yao and Cheng Lin and Qiu Shen and Zhenshan Bing and Xiao-Xiao Long and Xun Cao},
  journal = {arXiv preprint arXiv:2608.07045},
  year = {2026}
}

@article{chen2026v2pmanip,
  title = {{V2P-Manip: Learning Dexterous Manipulation from Monocular Human Videos}},
  author = {Kaihan Chen and Yanming Shao and Haifeng Ji and Xiaokang Yang and Yao Mu},
  journal = {arXiv preprint arXiv:2606.16436},
  year = {2026}
}

@inproceedings{huang2026repho,
  title = {{Recovering Physically Plausible Human-Object Interactions from Monocular Videos}},
  author = {Dingbang Huang and Etienne Vouga and Qixing Huang and Georgios Pavlakos},
  booktitle = {IEEE/CVF Conference on Computer Vision and Pattern Recognition (CVPR)},
  year = {2026}
}

@article{paliwal2026doasido,
  title = {{Do as I Do: Dexterous Manipulation Data from Everyday Human Videos}},
  author = {Bhawna Paliwal and Haritheja Etukuru and William Liang and Pieter Abbeel and Nur Muhammad Mahi Shafiullah and Jitendra Malik},
  journal = {arXiv preprint arXiv:2606.19333},
  year = {2026}
}

@article{mao2026omnihoi,
  title = {{OmniHOI: Dexterous Hand-Object Interaction from Monocular Human Video}},
  author = {Ting Mao and Yanming Shao and Ziheng Wang and Haoyu Liu and Yiqun Wang and Xuanye Wu and Yao Mu},
  journal = {arXiv preprint arXiv:2610.10855},
  year = {2026}
}

@article{weng2025hdmi,
  title = {{HDMI: Learning Interactive Humanoid Whole-Body Control from Human Videos}},
  author = {Haoyang Weng and Yitang Li and Nikhil Sobanbabu and Zihan Wang and Zhengyi Luo and Tairan He and Deva Ramanan and Guanya Shi},
  journal = {arXiv preprint arXiv:2509.16757},
  year = {2025}
}

@inproceedings{xu2025intermimic,
  title = {{InterMimic: Towards Universal Whole-Body Control for Physics-Based Human-Object Interactions}},
  author = {Sirui Xu and Hung Yu Ling and Yu-Xiong Wang and Liang-Yan Gui},
  booktitle = {IEEE/CVF Conference on Computer Vision and Pattern Recognition (CVPR)},
  year = {2025}
}

@inproceedings{luo2024omnigrasp,
  title = {{Omnigrasp: Grasping Diverse Objects with Simulated Humanoids}},
  author = {Zhengyi Luo and Jinkun Cao and Sammy Christen and Alexander Winkler and Kris Kitani and Weipeng Xu},
  booktitle = {Advances in Neural Information Processing Systems (NeurIPS)},
  year = {2024}
}

@article{peng2018deepmimic,
  title = {{DeepMimic: Example-Guided Deep Reinforcement Learning of Physics-Based Character Skills}},
  author = {Xue Bin Peng and Pieter Abbeel and Sergey Levine and Michiel van de Panne},
  journal = {ACM Transactions on Graphics},
  year = {2018}
}

@inproceedings{chao2021dexycb,
  title = {{DexYCB: A Benchmark for Capturing Hand Grasping of Objects}},
  author = {Yu-Wei Chao and Wei Yang and Yu Xiang and Pavlo Molchanov and Ankur Handa and Jonathan Tremblay and Yashraj S. Narang and Karl {Van Wyk} and Umar Iqbal and Stan Birchfield and Jan Kautz and Dieter Fox},
  booktitle = {IEEE/CVF Conference on Computer Vision and Pattern Recognition (CVPR)},
  year = {2021}
}

@inproceedings{liu2024taco,
  title = {{TACO: Benchmarking Generalizable Bimanual Tool-ACtion-Object Understanding}},
  author = {Yun Liu and Haolin Yang and Xu Si and Ling Liu and Zipeng Li and Yuxiang Zhang and Yebin Liu and Li Yi},
  booktitle = {IEEE/CVF Conference on Computer Vision and Pattern Recognition (CVPR)},
  year = {2024}
}

@article{schulman2017ppo,
  title = {{Proximal Policy Optimization Algorithms}},
  author = {Schulman, John and Wolski, Filip and Dhariwal, Prafulla and Radford, Alec and Klimov, Oleg},
  journal = {arXiv preprint arXiv:1707.06347},
  year = {2017}
}

@inproceedings{kareer2024egomimic,
  title = {{EgoMimic: Scaling Imitation Learning via Egocentric Video}},
  author = {Simar Kareer and Dhruv Patel and Ryan Punamiya and Pranay Mathur and Shuo Cheng and Chen Wang and Judy Hoffman and Danfei Xu},
  booktitle = {IEEE International Conference on Robotics and Automation (ICRA)},
  year = {2025}
}

@inproceedings{hoque2026egodex,
  title = {{EgoDex: Learning Dexterous Manipulation from Large-Scale Egocentric Video}},
  author = {Ryan Hoque and Peide Huang and David J. Yoon and Mouli Sivapurapu and Jian Zhang},
  booktitle = {International Conference on Learning Representations (ICLR)},
  year = {2026}
}

@article{yang2025egovla,
  title = {{EgoVLA: Learning Vision-Language-Action Models from Egocentric Human Videos}},
  author = {Ruihan Yang and Qinxi Yu and Yecheng Wu and Rui Yan and Borui Li and An-Chieh Cheng and Xueyan Zou and Yunhao Fang and Xuxin Cheng and Ri-Zhao Qiu and Hongxu Yin and Sifei Liu and Song Han and Yao Lu and Xiaolong Wang},
  journal = {arXiv preprint arXiv:2507.12440},
  year = {2025}
}

@inproceedings{luo2025beingh0,
  title = {{Vision-Language-Action Pretraining from Large-Scale Human Videos}},
  author = {Hao Luo and Yicheng Feng and Wanpeng Zhang and Sipeng Zheng and Ye Wang and Haoqi Yuan and Jiazheng Liu and Chaoyi Xu and Haiweng Xu and Qin Jin and Zongqing Lu},
  booktitle = {International Conference on Machine Learning (ICML)},
  year = {2026}
}

@inproceedings{punamiya2025egobridge,
  title = {{EgoBridge: Domain Adaptation for Generalizable Imitation from Egocentric Human Data}},
  author = {Ryan Punamiya and Dhruv Patel and Patcharapong Aphiwetsa and Pranav Kuppili and Lawrence Y. Zhu and Simar Kareer and Judy Hoffman and Danfei Xu},
  booktitle = {Advances in Neural Information Processing Systems (NeurIPS)},
  year = {2025}
}

@inproceedings{zhu2026chord,
  title = {{Learning Dexterous Manipulation Using Contact Wrench Guidance From Human Demonstration}},
  author = {Xinghao Zhu and Zixi Liu and Shalin Jain and Chenran Li and Milad Noori and Michael Andres Lin and Huihua Zhao and John Welsh and Mrinal Verghese and Wei Liu and Tingwu Wang and Xingye Da and Zhengyi Luo and Vishal Kulkarni and Naema Bhatti and Yuke Zhu and Linxi Fan and Bowen Wen and Danfei Xu and Soha Pouya and Yan Chang},
  booktitle = {Conference on Robot Learning (CoRL)},
  year = {2026}
}

@article{qiu2026gen2dex,
  title = {{Gen2Dex: Learning Dexterous Manipulation from Simulation-Initialized Generated Video Demonstrations}},
  author = {Xiaowen Qiu and Yian Wang and Haoxiang You and Chuang Gan},
  journal = {arXiv preprint arXiv:2610.24392},
  year = {2026}
}

@article{liu2025egozero,
  title = {{EgoZero: Robot Learning from Smart Glasses}},
  author = {Vincent Liu and Ademi Adeniji and Haotian Zhan and Siddhant Haldar and Raunaq Bhirangi and Pieter Abbeel and Lerrel Pinto},
  journal = {arXiv preprint arXiv:2505.20290},
  year = {2025}
}

@inproceedings{qiu2025hat,
  title = {{Humanoid Policy $\sim$ Human Policy}},
  author = {Ri-Zhao Qiu and Shiqi Yang and Xuxin Cheng and Chaitanya Chawla and Jialong Li and Tairan He and Ge Yan and David J. Yoon and Ryan Hoque and Lars Paulsen and Ge Yang and Jian Zhang and Sha Yi and Guanya Shi and Xiaolong Wang},
  booktitle = {Conference on Robot Learning (CoRL)},
  year = {2025}
}

@inproceedings{shi2025zeromimic,
  title = {{ZeroMimic: Distilling Robotic Manipulation Skills from Web Videos}},
  author = {Junyao Shi and Zhuolun Zhao and Tianyou Wang and Ian Pedroza and Amy Luo and Jie Wang and Jason Ma and Dinesh Jayaraman},
  booktitle = {IEEE International Conference on Robotics and Automation (ICRA)},
  year = {2025}
}

@inproceedings{lepert2025phantom,
  title = {{Phantom: Training Robots Without Robots Using Only Human Videos}},
  author = {Marion Lepert and Jiaying Fang and Jeannette Bohg},
  booktitle = {Conference on Robot Learning (CoRL)},
  year = {2025}
}

@article{niu2026egoaero,
  title = {{EgoAERO: Learning Dexterous Manipulation from a Single Egocentric Video without Object Assets}},
  author = {Yichen Niu and Haoran Lv and Xinrui Zhang and Xueyao Wan and Shiyu Gao and Ying Ai and Hui Xu and Yongqi Hu and Hengyi Zhang and Yang Xie and Zhaxizhuoma and Yue Zhao and Zhenshan Bing and Yan Ding and Jianxing Liu},
  journal = {arXiv preprint arXiv:2606.08057},
  year = {2026}
}

@article{wang2026egomatrix,
  title = {{EgoMatrix: Physically Faithful Dexterous Robot Demonstrations from Egocentric Human Videos}},
  author = {Ziheng Wang and Yanming Shao and Ting Mao and Kaihan Chen and Yiqun Wang and Xuanye Wu and Yao Mu},
  journal = {arXiv preprint arXiv:2610.18822},
  year = {2026}
}

@article{gao2026handmimicx,
  title = {{HandMimicX: Learning Human-Like Dexterous Manipulation via an Object-Centric Policy from Egocentric Videos}},
  author = {Zihan Gao and Yufei Liu and Yuhong Zhang and Zhen Yu and Xinhao Huang and Zhinan You and Kai W. Ho and Zipeng Ye and Peng Jiao and Haoqian Wang},
  journal = {arXiv preprint arXiv:2610.41336},
  year = {2026}
}

@article{chen2026dexx,
  title = {{Dex-X: Learning Visual-Tactile Dexterous Manipulation From Human Videos with Simulated Interaction}},
  author = {Ruoqu Chen and Feixiang Ruan and Liu Cao and Zihao Wang and Botian Xu and Shiqin Tong and Jiajun Liu and Mingzhi Pei and Chenyu Zhang and Wanli Xing and Kaifeng Zhang and Mengdi Xu},
  journal = {arXiv preprint arXiv:2609.07747},
  year = {2026},
  note = {Accepted at CoRL 2026}
}

@inproceedings{yuan2021simpoe,
  title = {{SimPoE: Simulated Character Control for 3D Human Pose Estimation}},
  author = {Ye Yuan and Shih-En Wei and Tomas Simon and Kris Kitani and Jason Saragih},
  booktitle = {IEEE/CVF Conference on Computer Vision and Pattern Recognition (CVPR)},
  year = {2021}
}

@article{shimada2020physcap,
  title = {{PhysCap: Physically Plausible Monocular 3D Motion Capture in Real Time}},
  author = {Soshi Shimada and Vladislav Golyanik and Weipeng Xu and Christian Theobalt},
  journal = {ACM Transactions on Graphics (TOG)},
  volume = {39},
  number = {6},
  year = {2020}
}

@inproceedings{luo2023phc,
  title = {{Perpetual Humanoid Control for Real-time Simulated Avatars}},
  author = {Zhengyi Luo and Jinkun Cao and Alexander Winkler and Kris Kitani and Weipeng Xu},
  booktitle = {IEEE/CVF International Conference on Computer Vision (ICCV)},
  year = {2023}
}

@inproceedings{allshire2025videomimic,
  title = {{Visual Imitation Enables Contextual Humanoid Control}},
  author = {Arthur Allshire and Hongsuk Choi and Junyi Zhang and David McAllister and Anthony Zhang and Chung Min Kim and Trevor Darrell and Pieter Abbeel and Jitendra Malik and Angjoo Kanazawa},
  booktitle = {Conference on Robot Learning (CoRL)},
  year = {2025}
}

@article{wang2023physhoi,
  title = {{PhysHOI: Physics-Based Imitation of Dynamic Human-Object Interaction}},
  author = {Yinhuai Wang and Jing Lin and Ailing Zeng and Zhengyi Luo and Jian Zhang and Lei Zhang},
  journal = {arXiv preprint arXiv:2312.04393},
  year = {2023}
}

@inproceedings{mu2026deximit,
  title = {{DexImit: Learning Bimanual Dexterous Manipulation from Monocular Human Videos}},
  author = {Juncheng Mu and Sizhe Yang and Yiming Bao and Hojin Bae and Tianming Wei and Linning Xu and Boyi Li and Huazhe Xu and Jiangmiao Pang},
  booktitle = {Robotics: Science and Systems (RSS)},
  year = {2026}
}

@inproceedings{pan2026spider,
  title = {{SPIDER: Scalable Physics-Informed Dexterous Retargeting}},
  author = {Chaoyi Pan and Changhao Wang and Haozhi Qi and Julen Urain and Zixi Liu and Homanga Bharadhwaj and Akash Sharma and Tingfan Wu and Guanya Shi and Jitendra Malik and Francois Hogan},
  booktitle = {IEEE/RSJ International Conference on Intelligent Robots and Systems (IROS)},
  year = {2026}
}

@article{sun2026donic,
  title = {{DONIC: Generalist Dexterous Bimanual Tracking Control from Human Demonstrations}},
  author = {Mingze Sun and Ziang Cao and Yuan Fei and Qiankuan Tao and Zihan Wang and Tianqi Liu and Junhao Chen and Haiwen Diao and Fangzhou Hong and Zhaoxi Chen and Ziwei Liu},
  journal = {arXiv preprint arXiv:2610.29997},
  year = {2026}
}

@article{cao2026acedata0,
  title = {{ACE-Data-0: Human-Centric Ambient Capture as Embodied Data Engine}},
  author = {Yukang Cao and Haozhe Xie and Beichen Wen and Runmao Yao and Yinghao Liu and Yue Huang and Zhichao Liao and Yunxiang Wang and Haiheng Liu and Xingshun Tian and Dawei Su and Long Zhuo and Dacheng Tao and Xiaogang Wang and Liang Pan and Ziwei Liu},
  journal = {arXiv preprint arXiv:2607.28625},
  year = {2026}
}

@article{sun2026egocpt,
  title = {{EgoCPT: Learning Dexterous Manipulation from a Single Ego-Centric Video with Contact-Aware Optimization}},
  author = {Zhixin Sun and Kairui Shi and Tianao Ren and Ming Yang and Mark Cutkosky and James Jingxi Xu},
  journal = {arXiv preprint arXiv:2610.17572},
  year = {2026}
}

@article{lee2026dexone2many,
  title = {{Dex-One2Many: Learning Dexterous Manipulation from a Single Human Demonstration}},
  author = {Jusuk Lee and Sungha Kim and Yeonsoo Park and Jonguk Cheon and Yoonkyo Jung and Yongjun You and H. Jin Kim and Jia-Bin Huang and Furong Huang and Youngseok Jang and Seungjae Lee},
  journal = {arXiv preprint arXiv:2610.12470},
  year = {2026}
}

@article{choi2026dexstitch,
  title = {{DexStitch: Learning and Composing Dexterous Skills from Human Videos via Contact-Aware Robotic Inpainting}},
  author = {Byeonggyeol Choi and Seongmin Jung and Unghui Nam and Youngbo Song and Sunhong Min and MinHyung Lee and Byonghyo Shim and Yongseok Lee},
  journal = {arXiv preprint arXiv:2610.17789},
  year = {2026}
}

@article{lee2026robotryon,
  title = {{Synthesizing Dexterous Robot Demonstrations from Human Videos via Virtual Try-On}},
  author = {Seungyong Lee and Suhyeok Jang and Minyoung Kim and Jinwoo Shin},
  journal = {arXiv preprint arXiv:2611.05163},
  year = {2026}
}

@article{chen2026videomanip,
  title = {{Dexterous Manipulation Policies from RGB Human Videos via 3D Hand-Object Trajectory Reconstruction}},
  author = {Hongyi Chen and Tony Dong and Tiancheng Wu and Liquan Wang and Yash Jangir and Yaru Niu and Yufei Ye and Homanga Bharadhwaj and Zackory Erickson and Jeffrey Ichnowski},
  journal = {arXiv preprint arXiv:2602.09013},
  year = {2026}
}
}

\clearpage
\maketitlesupplementary
\appendix

\section{Method Details}
\label{sec:supp_impl}

All method parameters below are shared across the Wuji, XHand, and Inspire hands.

\subsection{Training Configuration}
\label{sec:supp_training}

We implement \method in Isaac Lab~2.3 on Isaac Sim~5.1.
The policy runs at 30\,Hz, and each episode covers the full reference.
We train each policy with PPO~\cite{schulman2017ppo} using 6144 parallel environments for 300 iterations, with 24 steps per environment in each iteration.
The actor and the critic are MLPs, and the simulated object pose is given only to the critic.
\Cref{tab:supp_params} lists the PPO hyperparameters and method parameters, and \cref{tab:supp_reward} lists the reward weights and trust values.
The simulation parameters remain fixed throughout training.

\subsection{Reward Terms}
\label{sec:supp_reward}

\cref{tab:supp_reward} lists all reward terms.
The tracking terms are the terms $r^k_t$, with base weight $w_k$ and trust $\tau_k$ before and after contact.
The before-contact reward $r^{\mathrm{pre}}_t$ combines the main approach terms in \cref{eq:pre} with a fingertip smoothness penalty.
The after-contact reward $r^{\mathrm{post}}_t$ combines the main step displacement and lift terms in \cref{eq:post} with accumulated displacement and lift, drop and contact-loss penalties, and pose retention.
Equations~\eqref{eq:pre} and~\eqref{eq:post} show only the main terms; the table gives their weights and scales.
The contact reward is $r^{\mathrm{con}}_t$, and the three action terms form $r^{\mathrm{reg}}_t$.
The relative motion trend reward and early-termination penalty form $r^{\mathrm{aux}}_t$.
The object targets are taken from the reference object trajectory smoothed with a centered temporal window, and the velocity targets are its finite differences.
Each tracking term is an exponential kernel of its tracking error, with the scale listed in \cref{tab:supp_reward}.

\begin{table*}[t]
  \centering
  \small
  \setlength{\tabcolsep}{0pt}
  \begin{tabular*}{\textwidth}{@{\extracolsep{\fill}}lccc@{\hspace{2.5em}}lcc@{}}
    \toprule
    Term & Weight & $\tau$ (pre\,/\,post) & Scale & Term & Weight & Scale \\
    \midrule
    \textit{Tracking terms} & & & & \textit{Before contact} & & \\
    \quad Object position & 1.5 & 0 / 0.1 & 0.015\,m & \quad Approach distance $-\phi(d_t/\ell)$ & 1.5 & $x_0 = 3$ \\
    \quad Object linear velocity & 1.0 & 0 / 1 & 1.0\,m/s & \quad Approach progress & 1.0 & $\sigma = 0.02$\,m \\
    \quad Object angular velocity & 1.0 & 0 / 0.8 & 3.14\,rad/s & \quad Approach smoothness & $-0.08$ & 0.01 \\
    \quad Wrist position & 0.05 & 1 / 0.1 & 0.02\,m & \textit{After contact} & & \\
    \quad Wrist rotation & 0.05 & 1 / 0.1 & 0.2\,rad & \quad Step displacement & $3.0 \times 0.15$ & 0.004\,m \\
    \textit{Whole episode} & & & & \quad Step lift & $3.0 \times 0.15$ & 0.003\,m \\
    \quad Contact reward $r^{\text{con}}_t$ & 0.35 & -- & 0.5\,N & \quad Accumulated displacement & $3.0 \times 0.20$ & 0.05\,m \\
    \quad Relative motion trend & 0.30 & -- & 0.05\,m/s & \quad Accumulated lift & $3.0 \times 0.50$ & 0.05\,m \\
    \quad Early termination & $-10$ & -- & -- & \quad Object drop & $-0.75$ & 0.02\,m \\
    \quad Action magnitude & 0.5 & -- & 1.0 & \quad Contact loss & $-0.60$ & -- \\
    \quad Action rate & 1.0 & -- & 0.5 & \quad Pose retention & $-0.4$ & 0.05\,m \\
    \quad Action out of bounds & 1.0 & -- & 1.0 & & & \\
    \bottomrule
  \end{tabular*}
  \caption{\textbf{Reward terms.}
  The tracking terms are scaled by the trust $\tau$ before and after contact, and the stage terms are active only in their stage.
  The four carry terms share a weight of 3.0 and are split by the factors shown.
  All terms are scaled by the control step except the early-termination penalty, which applies in full.}
  \label{tab:supp_reward}
\end{table*}

\subsection{Method Parameters}
\label{sec:supp_params}

\Cref{tab:supp_params} lists the parameters of the contact gate, the action and bias correction, and pre-contact state replay, together with the PPO hyperparameters.

\begin{table}[t]
  \centering
  \footnotesize
  \setlength{\tabcolsep}{0pt}
  \begin{tabular*}{\columnwidth}{@{\extracolsep{\fill}}ll@{}}
    \toprule
    Parameter & Value \\
    \midrule
    \multicolumn{2}{@{}l}{\textit{Contact gate}} \\
    Force threshold $f_0$ & 0.5\,N \\
    Proximity to the object surface & within 3.5\,cm \\
    \midrule
    \multicolumn{2}{@{}l}{\textit{Action and bias correction}} \\
    Finger residual scale & $2.0 \times 3.2\,\Delta t$\,rad \\
    Wrist translation scales $(\alpha_{\parallel},\alpha_{\perp})$ & $(6\Delta t,\Delta t)$\,m \\
    Wrist rotation residual scale & $3.2\,\Delta t$\,rad \\
    Translation bias: $\rho$ & 0.95 \\
    Translation bias: $Q$ / $R_t$ (post) & $10^{-6}$ / $10^{-4}$ \\
    Translation bias: $R_t$ (pre) & $10^{-3}$ \\
    Pre-contact shell radius & 3.5\,cm \\
    Pre-contact center-distance limit & 25\,cm \\
    Pre-contact rotation cap & 0.5\,rad \\
    Rotation bias: $\rho_r$ & 0.943 \\
    Rotation bias: $Q$ / $R_t$ (post) & $5.7\times10^{-5}$ / $5.7\times10^{-3}$ \\
    Rotation bias: $R_t$ (pre) & $5.7\times10^{-2}$ \\
    \midrule
    \multicolumn{2}{@{}l}{\textit{Pre-contact state replay}} \\
    Initial probability $\beta$ & 0.5 \\
    Annealing of $\beta$ & linear to 0, iterations 100--240 \\
    Reference frames & 3 to 35 \\
    Fingertip force & below 0.5\,N \\
    Nearest fingertip distance & 0.008 to 0.10\,m \\
    Object height above the table & $-0.005$ to 0.02\,m \\
    Object linear / angular speed & below 0.04\,m/s / 0.4\,rad/s \\
    Consecutive qualified steps & 3 \\
    \midrule
    \multicolumn{2}{@{}l}{\textit{PPO}} \\
    Parallel environments & 6144 \\
    Iterations / steps per iteration & 300 / 24 \\
    Actor and critic MLP & $(1024, 512, 256, 128)$, ELU \\
    Learning rate & $5\times10^{-5}$, fixed \\
    Discount / GAE parameter & 0.998 / 0.95 \\
    Clip ratio / entropy coefficient & 0.2 / 0.002 \\
    Mini-batches / learning epochs & 4 / 2 \\
    \bottomrule
  \end{tabular*}
  \caption{\textbf{Method parameters.}
  $\Delta t = 1/30$\,s is the control step, and pre and post denote before and after contact.}
  \label{tab:supp_params}
\end{table}

\subsection{Bias Estimate}
\label{sec:supp_rotbias}

\paragraph{Translation before contact.}
We use a spherical shell of radius $r_s=0.035$\,m centered at the reference object position $\bar{\mathbf{p}}^o_t$.
Let $\mathbf{x}_i$ be the five simulated fingertip positions and $\mathbf{c}_t=\frac{1}{5}\sum_{i=1}^{5}\mathbf{x}_i$ their centroid.
For a vector $\mathbf{v}$ toward the shell center, define the gap
\begin{equation}
  \mathbf{s}(\mathbf{v}) =
  \begin{cases}
    (1-r_s/\|\mathbf{v}\|_2)\mathbf{v}, & \|\mathbf{v}\|_2>r_s, \\
    \mathbf{0}, & \text{otherwise}.
  \end{cases}
  \label{eq:supp_gap}
\end{equation}
Before contact, \cref{eq:bias} replaces the innovation with $\mathbf{g}_t=\mathbf{s}(\bar{\mathbf{p}}^o_t-\mathbf{c}_t)$.
The update is used only when $\|\bar{\mathbf{p}}^o_t-\mathbf{c}_t\|_2<0.25$\,m.
The shell provides a coarse bias-correction target centered at the reference object position; the simulator retains the object's collision geometry.
It uses a ten times larger $R_t$ than after contact, and the gain stays near 0.01.

\paragraph{Wrist rotation.}
Let $\mathbf{R}^w_t$ and $\bar{\mathbf{R}}^w_t$ be the simulated and reference wrist rotations.
We update the rotation bias by composition on $SO(3)$.
Write $\operatorname{Exp}(\mathbf{v})=\exp([\mathbf{v}]_\times)$ and $\operatorname{Log}(\mathbf{R})=\log(\mathbf{R})^\vee$, where $[\cdot]_\times$ is the skew-symmetric matrix.
The prediction and the after-contact innovation are
\begin{equation}
\begin{aligned}
  \mathbf{B}^{-}_t &= \operatorname{Exp}(\rho_r\,\mathbf{b}^r_{t-1}), \\
  \mathbf{M}_t &= \mathbf{R}^w_t (\bar{\mathbf{R}}^w_t)^\top, \\
  \mathbf{e}^r_t &= \operatorname{Log}\!\big(\mathbf{M}_t (\mathbf{B}^{-}_t)^\top\big).
\end{aligned}
\label{eq:supp_rot_pred}
\end{equation}
The update is
\begin{equation}
  \mathbf{b}^r_t = \operatorname{Log}\!\big(
  \operatorname{Exp}(\kappa^r_t\mathbf{e}^r_t)\,\mathbf{B}^{-}_t\big).
  \label{eq:supp_rot_update}
\end{equation}
The gain $\kappa^r_t$ and variance follow the scalar recursion in \cref{sec:method_bias}, with the rotation decay $\rho_r$ and variances in \cref{tab:supp_params}.
In \cref{eq:action}, the bias is applied by left multiplication, $\operatorname{Exp}(\mathbf{b}^r_t)\bar{\mathbf{R}}^w_t$.

Before contact, we replace $\mathbf{e}^r_t$ with a small rotation $\boldsymbol{\omega}_t$ fitted by regularized least squares to the gaps between the simulated fingertips and the reference object, and clip $\|\boldsymbol{\omega}_t\|_2$ to at most 0.5\,rad.
This update uses the same center-distance limit as the translation update and a ten times larger $R_t$ than after contact.
Outside this limit, only the prediction is retained.

\subsection{Hand-Specific Parameters}
\label{sec:supp_hands}

We use three dexterous hands with different kinematics: the Wuji hand with 20 finger joints, the XHand with 12 finger joints, and the Inspire hand with 6 actuated finger joints.
Each hand is mounted on a floating 6-DoF wrist, and each fingertip has a contact force sensor in simulation.
Physical parameters, including the finger PD gains, follow the official model of each hand.
The Wuji hand is simulated at 120\,Hz, and the XHand and Inspire hands are simulated at 480\,Hz, all with a 30\,Hz policy.

\section{Datasets and Reference Generation}
\label{sec:supp_data}

\subsection{DexYCB and TACO Sequences}
\label{sec:supp_seq}

DexYCB~\cite{chao2021dexycb} contains single-hand grasping of household objects, while TACO~\cite{liu2024taco} contains tool-use interactions with more complex object motions.
We follow C2Dex~\cite{ren2026c2dex} and use the same 45 DexYCB and 30 TACO sequences.

\subsection{ACE-Data-0 Dataset}
\label{sec:supp_ace}

ACE-Data-0~\cite{cao2026acedata0} records hand--object interactions with eight calibrated cameras and an OptiTrack system.
K1 uses a monocular hand estimate, and K2--K8 use hand poses triangulated from the corresponding number of views.
We evaluate K1, K2, K3, K4, K5, K6, and K8 on seven tasks: the three tasks in \cref{tab:ace} and four additional tasks in \cref{sec:supp_ace_more}.
In every setting, the object reference and the object evaluation target both come from OptiTrack, so K changes only the hand reference.
The number of views controls the reference construction; it does not guarantee a monotonic decrease in error for every task.

\subsection{Reference Generation}
\label{sec:supp_ref}

For each DexYCB and TACO sequence, we estimate hand poses with HaMeR~\cite{pavlakos2024hamer} and object poses with MegaPose~\cite{labbe2022megapose} from a single camera view.
Ground-truth annotations are used for evaluation and reference-error analysis; baseline input settings are described below.

\section{Evaluation Protocol and Baselines}
\label{sec:supp_eval}

\subsection{Success Metric}
\label{sec:supp_metric}

For DexYCB and TACO, we follow the relaxed criterion of C2Dex~\cite{ren2026c2dex} and report the trajectory success rate.
We compute the absolute trajectory errors of the simulated object position and orientation against the ground-truth object trajectory.
A trajectory succeeds if the position error is at most 0.10\,m and the orientation error is at most 1.00\,rad.
Incomplete or invalid trajectories count as failures.
Each policy is evaluated from the first frame, and pre-contact state replay is disabled during evaluation.
We also report the training time per task.

\subsection{Baselines}
\label{sec:supp_baselines}

\cref{tab:main} separates three input settings.
The RGB-video group contains DexImit~\cite{mu2026deximit}, Do As I Do~\cite{paliwal2026doasido}, and C2Dex~\cite{ren2026c2dex}.
Their results are taken from C2Dex's end-to-end trajectory-generation comparison, which starts from monocular human videos and includes each method's reconstruction and retargeting.
The GT-trajectory and estimated-trajectory groups instead evaluate methods on supplied hand--object references.
These include REGRIND~\cite{feng2026regrind}, DexMachina~\cite{mandi2026dexmachina}, ViViDex~\cite{chen2025vividex}, CHORD~\cite{zhu2026chord}, ConTrack~\cite{liang2026contrack}, and SPIDER~\cite{pan2026spider}.
SPIDER uses sampling-based optimization in simulation, while the other baselines learn per-task RL policies.
For the baselines we reproduce, we use the same success thresholds and failure rules as in \cref{sec:supp_metric}.
The reported Wuji REGRIND result uses 300 PPO iterations.
The hand embodiment is listed for each row; cross-hand results do not isolate the effect of the learning method.

\section{ACE Experiments}
\label{sec:supp_ace_exp}

\begin{table}[t]
  \centering
  \small
  \setlength{\tabcolsep}{4pt}
  \begin{tabular}{@{}llcr@{}}
    \toprule
    Task & Recording & Window (s) & $N$ \\
    \midrule
    Knife & \texttt{20260703\_140050} & 42.0--54.0 & 361 \\
    White bottle & \texttt{20260708\_112118} & 378.6--381.3 & 81 \\
    Kettle & \texttt{20260703\_195309} & 8.0--11.0 & 90 \\
    \bottomrule
  \end{tabular}
  \caption{\textbf{ACE task segments.}
  Each segment is taken from \texttt{CLIP001} of the recording.
  $N$ is the reference length in samples at 30\,Hz.}
  \label{tab:supp_ace_clips}
\end{table}

\paragraph{Tasks.}
We use one local interaction from \texttt{CLIP001} of each recording in \cref{tab:supp_ace_clips}.
The knife task holds and controls the knife through the demonstrated up-and-down motion.
The bottle task moves the white bottle horizontally toward the demonstrated target.
The kettle task approaches the handle, makes contact, and lifts and moves the kettle.
All tasks use a single right Wuji hand.
The full recordings contain several actions; each training task covers only the selected segment.

\paragraph{Training and evaluation.}
\cref{tab:ace} compares \method with our reproduction of REGRIND~\cite{feng2026regrind} on ACE-Data-0.
We train with 6144 parallel environments for 300 iterations and evaluate the final checkpoint.
Each entry uses 128 evaluation replicas of the trained policy.
Within each task, all settings use the same OptiTrack object target.
A trajectory succeeds if the object position error stays within 10\,mm and the orientation error within 1.00\,rad of this target.

\subsection{Additional Tasks}
\label{sec:supp_ace_more}

\begin{table*}[t]
  \centering
  \small
  \setlength{\tabcolsep}{5pt}
  \begin{tabular}{@{}l@{\hspace{6pt}}rr@{\hspace{8pt}}lrrrrrrrr@{}}
    \toprule
    Task & $N$ & $N/30$ (s) & Method & K1 & K2 & K3 & K4 & K5 & K6 & K8 & Avg. \\
    \midrule
    \rowcolor{black!6}
    \cellcolor{white}\multirow{2}{*}{Teacup} & \cellcolor{white}\multirow{2}{*}{90} & \cellcolor{white}\multirow{2}{*}{3.0} & \textbf{\method} & 75.0 & 100 & 71.9 & 28.9 & 43.8 & 99.2 & 99.2 & 74.0 \\
     & & & REGRIND~\cite{feng2026regrind} & 0 & 4.7 & 14.8 & 0 & 57.8 & 78.1 & 84.4 & 34.3 \\
    \midrule
    \rowcolor{black!6}
    \cellcolor{white}\multirow{2}{*}{Plant pot} & \cellcolor{white}\multirow{2}{*}{120} & \cellcolor{white}\multirow{2}{*}{4.0} & \textbf{\method} & 59.4 & 75.8 & 58.6 & 96.1 & 100 & 100 & 100 & 84.3 \\
     & & & REGRIND~\cite{feng2026regrind} & 0 & 0 & 0 & 7.8 & 44.5 & 84.4 & 100 & 33.8 \\
    \midrule
    \rowcolor{black!6}
    \cellcolor{white}\multirow{2}{*}{Green basin} & \cellcolor{white}\multirow{2}{*}{90} & \cellcolor{white}\multirow{2}{*}{3.0} & \textbf{\method} & 68.0 & 52.3 & 79.7 & 88.3 & 96.1 & 100 & 100 & 83.5 \\
     & & & REGRIND~\cite{feng2026regrind} & 0 & 0 & 0 & 0 & 59.4 & 100 & 100 & 37.1 \\
    \midrule
    \rowcolor{black!6}
    \cellcolor{white}\multirow{2}{*}{Orange can} & \cellcolor{white}\multirow{2}{*}{57} & \cellcolor{white}\multirow{2}{*}{1.9} & \textbf{\method} & 100 & 100 & 100 & 100 & 100 & 100 & 100 & 100 \\
     & & & REGRIND~\cite{feng2026regrind} & 0 & 0 & 0 & 3.1 & 33.6 & 100 & 100 & 33.8 \\
    \bottomrule
  \end{tabular}
  \caption{\textbf{Additional ACE-Data-0 tasks.}
  Success rates (\%) with Wuji over 128 evaluation replicas per entry.
  $N$ is the reference length in samples at 30\,Hz, and $N/30$ is the episode duration.
  Avg. averages the seven settings.}
  \label{tab:supp_ace_more}
\end{table*}

\Cref{tab:supp_ace_more} extends \cref{tab:ace} to four further ACE-Data-0 tasks: a teacup, a plant pot, a green basin, and an orange can.
Training, evaluation, and the success criterion follow the protocol above.
Averaged over the four tasks, \method reaches 75.6\% with K1 and 99.8\% with K8, whereas REGRIND reaches 0\% and 96.1\%.
REGRIND stays below 15\% on all four tasks from K1 to K4 and exceeds 60\% only from K6 onward.
Success of \method is not monotonic in K.
The clearest case is the teacup, where it falls to 28.9\% at K4 and 43.8\% at K5, below its 75.0\% at K1; the wrist and fingertip errors in \cref{tab:supp_ace_noise} do not account for this drop.

\subsection{Hand Reference Error across Views}
\label{sec:supp_ace_noise}

\begin{table*}[t]
  \centering
  \small
  \setlength{\tabcolsep}{4.5pt}
  \begin{tabular}{@{}lrrrrrrr@{\hspace{14pt}}rrrrrrr@{}}
    \toprule
    & \multicolumn{7}{c}{Wrist (mm)} & \multicolumn{7}{c}{Robot fingertips (mm)} \\
    \cmidrule(r{10pt}){2-8} \cmidrule{9-15}
    Task & K1 & K2 & K3 & K4 & K5 & K6 & K8 & K1 & K2 & K3 & K4 & K5 & K6 & K8 \\
    \midrule
    Knife        & 13.7 & 5.3 & 4.7 & 3.8 & 3.8 & 4.1 & 0.0 & 16.1 & 3.7 & 49.5 & 5.6 & 7.0 & 5.2 & 0.0 \\
    White bottle & 71.2 & 5.8 & 7.1 & 5.7 & 5.0 & 3.6 & 0.0 & 81.8 & 10.7 & 10.8 & 12.0 & 10.1 & 10.3 & 0.0 \\
    Kettle       & 81.1 & 8.1 & 5.4 & 7.5 & 4.5 & 3.5 & 0.0 & 86.4 & 6.9 & 4.0 & 5.6 & 6.4 & 5.5 & 0.0 \\
    Teacup       & 45.1 & 9.6 & 6.5 & 3.8 & 3.3 & 3.1 & 0.0 & 72.9 & 12.3 & 12.8 & 4.7 & 5.6 & 4.6 & 0.0 \\
    Plant pot    & 109.2 & 3.1 & 3.6 & 3.4 & 3.1 & 2.5 & 0.0 & 122.2 & 11.7 & 25.7 & 12.5 & 16.5 & 14.3 & 0.0 \\
    Green basin  & 116.9 & 5.7 & 5.2 & 4.7 & 4.8 & 3.3 & 0.0 & 127.5 & 12.2 & 10.8 & 8.5 & 9.2 & 5.2 & 0.0 \\
    Orange can   & 84.8 & 7.5 & 5.9 & 2.5 & 2.3 & 2.4 & 0.0 & 81.1 & 14.4 & 10.3 & 9.3 & 8.4 & 10.0 & 0.0 \\
    \bottomrule
  \end{tabular}
  \caption{\textbf{Hand reference error relative to K8 on ACE-Data-0.}
  RMS position error over the reference frames for the human wrist and for the fingertips of the retargeted robot hand.
  K8 serves as the reference proxy, so its error is zero by construction.
  The object reference is identical across settings.}
  \label{tab:supp_ace_noise}
\end{table*}

\Cref{tab:supp_ace_noise} quantifies how the hand reference changes with the number of views.
Errors are measured against the K8 triangulation, which is the most constrained reference available but not independent ground truth for the hand.
Since K2--K6 use subsets of the same camera rig, their errors measure agreement with K8 rather than absolute accuracy.
The monocular K1 reference differs most, with wrist errors of 13.7 to 116.9\,mm and fingertip errors of 16.1 to 127.5\,mm.
From K2 onward, all wrist errors fall below 10\,mm, while fingertip errors remain irregular, for example 49.5\,mm for the knife at K3.
REGRIND nevertheless fails at many K2--K4 settings with wrist errors below 10\,mm (\cref{tab:ace,tab:supp_ace_more}), so these RMS errors do not fully explain its dependence on K.

\section{Additional Analysis}
\label{sec:supp_analysis}

\subsection{Additional Reference-Error Analysis on DexYCB}
\label{sec:supp_reference_noise}

\begin{figure}[!ht]
  \centering
  \includegraphics[width=\columnwidth]{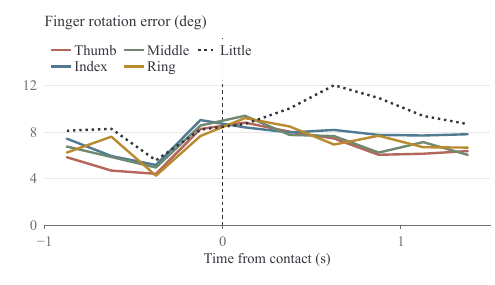}
  \caption{\textbf{Finger rotation errors on DexYCB.}
  Median bone-direction errors after palm alignment, shown separately for the five fingers on 42 contact-aligned sequences.}
  \label{fig:supp_finger_noise}
\end{figure}

\begin{figure*}[t]
  \centering
  \includegraphics[width=\textwidth]{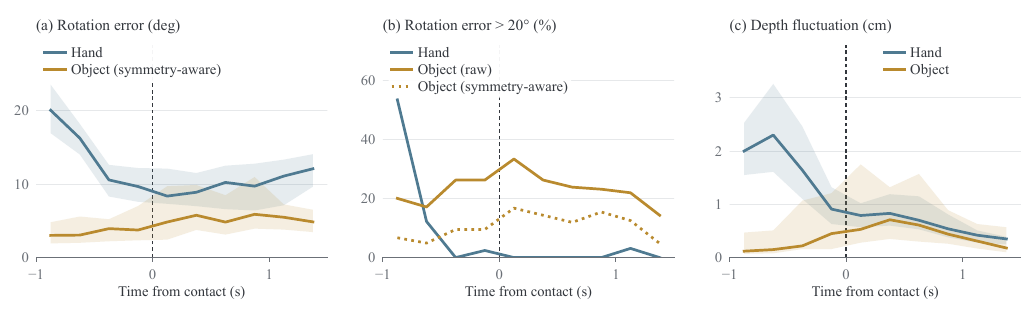}
  \caption{\textbf{Additional pose-error diagnostics on DexYCB.}
  (a)~Rotation errors. (b)~Fraction of sequences with within-bin median rotation error above $20^\circ$.
  (c)~Depth-offset standard deviation in a 0.5\,s window.
  Curves summarize 42 contact-aligned sequences; (a,c) show medians and interquartile ranges.}
  \label{fig:supp_pose_noise}
\end{figure*}

We complement \cref{fig:noise} with per-finger rotation errors and additional pose diagnostics.
All curves use the same 42 DexYCB sequences with observed ground-truth contact, aligned at contact onset.
Each 0.25\,s bin first takes the median within each available sequence, then aggregates across sequences.
The number of available sequences varies with time; the plots summarize different tasks rather than a controlled change in noise.

\paragraph{Finger rotation.}
\cref{fig:supp_finger_noise} averages the three bone-direction errors of each finger after palm alignment.
The curves rise around contact, with the little finger reaching the largest post-contact error.
The rise starts before contact, and the fingers do not follow a uniform post-contact trend.
This angular measure differs from the positional finger residual used to group tasks in \cref{fig:noise}(a).

\begin{figure*}[t]
  \centering
  \includegraphics[width=\textwidth]{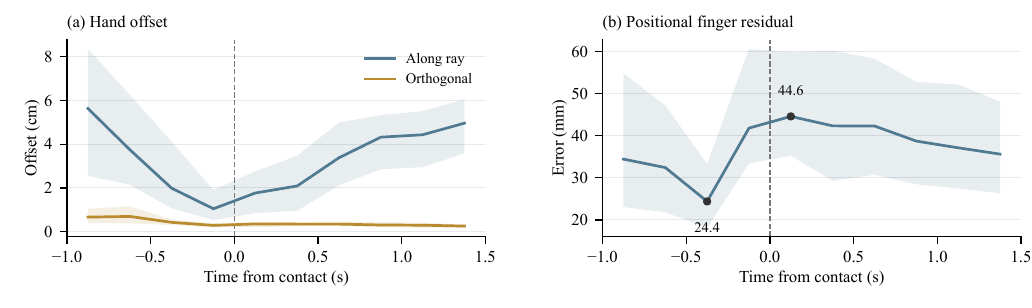}
  \caption{\textbf{Reference-error curves underlying \cref{fig:teaser}(b).}
  Hand offsets and positional finger residuals. Curves show bin medians with interquartile ranges; markers identify the two finger-error values used in the teaser.}
  \label{fig:supp_teaser_source}
\end{figure*}

\paragraph{Statistics in the teaser.}
\Cref{fig:supp_teaser_source} shows the curves used in \cref{fig:teaser}(b).
Averaging the ten bin medians from $-1$ to $1.5$\,s gives 3.337\,cm along the viewing ray and 0.402\,cm orthogonally, shown as 3.3 and 0.4\,cm (about $8\times$).
The teaser compares positional finger residuals of 24.4\,mm at $-0.375$\,s and 44.6\,mm at $+0.125$\,s, an increase of 82.8\% (rounded to 83\%).
Averaging the bin medians before and after contact gives 33.3 and 40.1\,mm, respectively; the rise already begins before contact.
These bin averages differ from the stage medians over sequences in \cref{sec:exp_error}.

\paragraph{Linear motion.}
In \cref{fig:noise}(c), the smoothed-reference velocity error is below the per-frame error throughout the plotted interval.
The trend error compares smoothed estimated motion with smoothed ground truth, whereas the per-frame error uses unsmoothed velocities.
After contact, both errors are generally smaller than the true speed.
This complements the angular-velocity analysis in \cref{fig:noise}(d), where the per-frame error is comparable to the motion signal.
It supports using smoothed motion trends, but does not by itself measure their effect on policy success.

\paragraph{Rotation and symmetry.}
In \cref{fig:supp_pose_noise}(a), the median hand rotation error decreases during approach and remains nonzero after contact.
The symmetry-aware object error increases around contact.
Panel (b) complements these medians with the frequency of large errors.
Accounting for the assumed object symmetries reduces this frequency in every plotted bin; this changes the evaluation, not the predictions.
These proportions use the available sequences in each bin, not individual frames as independent samples.

\paragraph{Offset magnitude and variation.}
\cref{fig:supp_pose_noise}(c) measures the local standard deviation of the signed viewing-ray offset in a centered 0.5\,s window.
The hand offset fluctuates less near and after contact, although its magnitude remains substantial in \cref{fig:noise}(b).
This distinction motivates the slowly varying bias model, but does not establish that every sequence has a constant, removable offset.
The decrease begins before contact; these curves do not establish that contact itself causes the change.

\subsection{Additional Ablations}
\label{sec:supp_ablation}

\subsubsection{Lift Acquisition during Execution}
\label{sec:supp_lift_acquisition}

\begin{figure}[t]
  \centering
  \includegraphics[width=\columnwidth]{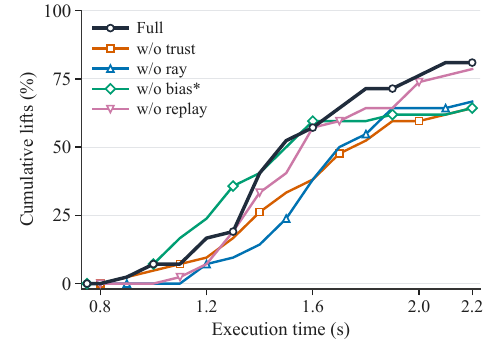}
  \caption{\textbf{Cumulative lift acquisition during policy execution.}
  All curves use the same 42 Wuji tasks and final checkpoints.
  Observed cumulative proportions are sampled every 0.1\,s and connected by straight lines; markers are shown sparsely.
  Bias* denotes the w/o estimated bias variant in \cref{tab:ablation}.}
  \label{fig:supp_lift_acquisition}
\end{figure}

\begin{table*}[t]
  \centering
  \caption{\textbf{Task-specific success criteria.}
  Each task is considered successful when all specified actions are completed.}
  \label{tab:real_success_criteria}
  \small
  \renewcommand{\arraystretch}{1.2}
  \begin{tabular}{@{}p{0.21\textwidth}p{0.75\textwidth}@{}}
    \toprule
    Task & Success Criterion \\
    \midrule
    Clean Shoes &
    Successfully grasp the brush, bring its bristles into contact with the shoe, perform brushing strokes over the target area, and place the brush back on the table. \\

    Stack Blocks &
    Successfully grasp a block, move it above another block, align and place it on top, and release it while maintaining a stable stack. \\

    Pour Water &
    Successfully grasp the kettle, position its spout above the cup, tilt it to pour water into the cup, return it to an upright position, and place it back on the table. \\

    Water Plants &
    Successfully grasp the watering can, aim its spout at the designated location of the potted plant, tilt it and maintain the tilted pose for 3 seconds, and then place it back on the table. \\

    Put Fruit in Bag &
    Successfully grasp the fruit, move it above the bag opening, place it inside the bag, and release it while ensuring that it remains inside. \\

    Place Ball in Basket &
    Successfully grasp the tennis ball, move it above the basket, release it, and ensure that it remains inside the basket. \\

    Fill Cup from Dispenser &
    Successfully grasp the cup, position it beneath the dispenser outlet, maintain it at the designated position for the dispensing action, and then place it back on the table. \\

    Iron Clothes &
    Successfully grasp the iron, bring its soleplate into contact with the clothing, perform ironing strokes over the target area, and place the iron back at its designated location. \\

    Place Bowl on Plate &
    Successfully grasp the bowl, move it above the plate, align and place it on the plate, and release it while maintaining a stable position. \\

    Cut Tofu &
    Successfully grasp the kitchen knife, position its blade along the target cutting line, press it through the tofu to produce at least two separate pieces, and place the knife back on the table. \\
    \bottomrule
  \end{tabular}
\end{table*}

\paragraph{Protocol.}
We compare the full method with four component deletions on noisy DexYCB references using the final checkpoint after 300 iterations.
We retain the 42 tasks with evaluations available for all five configurations; three tasks each lack one deletion evaluation and are excluded from every curve.
Each task is trained once per configuration, and the full-method results are the runs reported in \cref{tab:ablation}.

At 30\,Hz, a sustained-lift event starts at the first of three consecutive recorded states whose object-root height is at least 5\,cm above its first recorded value.
States from the first episode reset onward are excluded.
At each plotted time, we divide the number of tasks that have reached this event by 42, retaining non-events in the denominator.
The common 2.20\,s horizon ensures that all three frames needed to identify an event onset are observable.
No events precede the displayed interval.
This height-based proxy measures lift occurrence, separately from the trajectory-success criterion in \cref{sec:supp_metric}.

\paragraph{Component effects.}
By 2.20\,s, the full method has lifted in 34/42 tasks, compared with 27/42 without reward trust, 28/42 without viewing-ray expansion, 27/42 without the estimated bias, and 33/42 without replay (\cref{fig:supp_lift_acquisition}).
The full method reaches more lift events than the first three deletions, while replay yields a smaller endpoint difference.
The no-bias curve is higher during part of the early interval but reaches a lower endpoint, showing that higher lift coverage need not imply uniformly earlier lifting.
These curves jointly describe event occurrence and timing during execution; they do not measure training convergence or grasp retention.

\section{Real-World Experiments}
\label{sec:supp_real}

\subsection{Hardware and Setup}
\label{sec:supp_real_setup}

We deploy our learned policies on a Tianji robotic arm equipped with a first-generation Wuji Hand.
Human demonstration videos are recorded using a GoPro camera at 30 fps.

\subsection{Success Criteria}
\label{sec:supp_real_tasks}

We evaluate ten everyday manipulation tasks: Clean Shoes, Stack Blocks, Pour Water, Water Plants, Put Fruit in Bag, Place Ball in Basket, Fill Cup from Dispenser, Iron Clothes, Place Bowl on Plate, and Cut Tofu.
These tasks cover diverse manipulation skills, including grasping, tool use, precise object placement, and interactions with liquids and deformable objects.
Each task is evaluated over 10 trials. A trial is considered successful only when all required actions for the corresponding task are completed.
The task-specific success criteria are summarized in \cref{tab:real_success_criteria}.

\subsection{Deployment}
\label{sec:supp_real_deploy}

For each task, we first record a monocular RGB demonstration
video using a GoPro camera. We estimate the human hand pose
with HaMeR and the object pose with MegaPose, and retarget
the estimated hand motion to the robot to obtain the
reference trajectory $\{\bar{\mathbf{q}}_t,
\bar{\mathbf{T}}^o_t\}_{t=0}^{T-1}$.
We then train a task-specific policy using PPO in simulation,
where the policy learns residual actions on top of the
reference trajectory.

For real-world execution, we transfer the trained policy
to the Tianji robotic arm equipped with a first-generation
Wuji Hand. The policy takes robot proprioception, the
reference trajectory, and fingertip contact forces as
observations, and outputs residual actions to correct the
reference motion. The resulting target configurations
are executed by the robot controller.

\begin{figure*}[p]
  \centering
  \includegraphics[width=\textwidth,height=0.86\textheight,keepaspectratio]{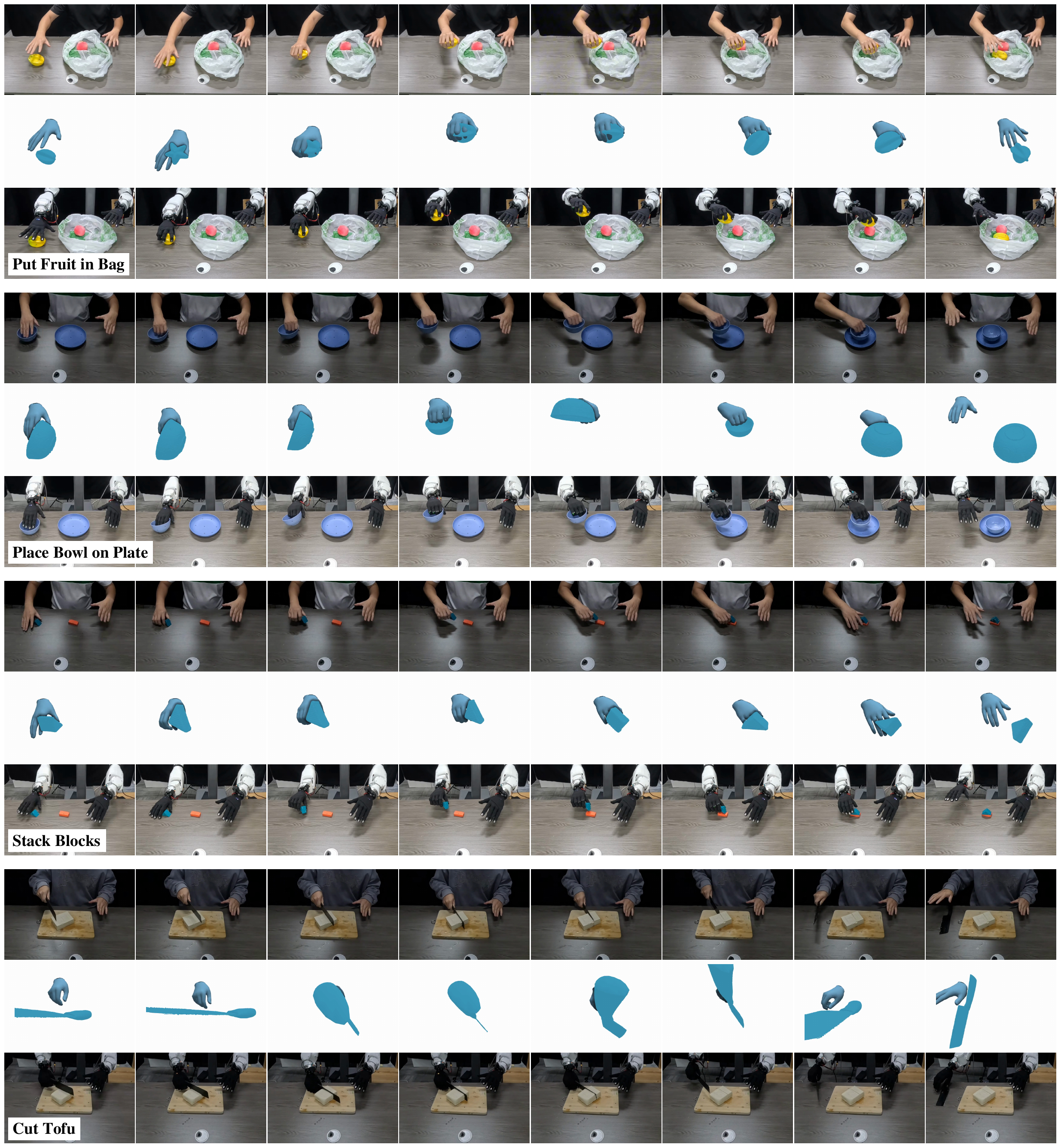}
  \caption{\textbf{Additional real-world executions.}
  Complementing \cref{fig:real}, we show fruit bagging, bowl placement, block stacking, and tofu cutting.
  For each task, eight columns show successive stages from left to right.
  The top row shows the monocular human demonstration, and the middle row shows hand--object estimates from the same video frames.
  The bottom row shows the learned policy executing the task on a Tianji arm with a first-generation Wuji Hand, with frames matched by action stage.}
  \label{fig:supp_real_additional}
\end{figure*}

\Cref{fig:supp_real_additional} shows additional real-world executions for four tasks.

\IfFileExists{sec/qualitative_appendix.tex}{\clearpage
\onecolumn
\section{Additional Qualitative Results}
\label{sec:supp_qualitative}

\Cref{fig:supp_gallery} complements \cref{fig:qualitative} with eight additional DexYCB~\cite{chao2021dexycb} sequences.
Each row shows the RGB frame, the noisy monocular reference, and the successful final-frame grasps of the Wuji, XHand, and Inspire policies trained from that reference.
Red dashed circles mark visible reference errors, such as hand--object gaps and misalignment.

\begin{figure*}[!ht]
  \centering
  \includegraphics[width=0.8\textwidth]{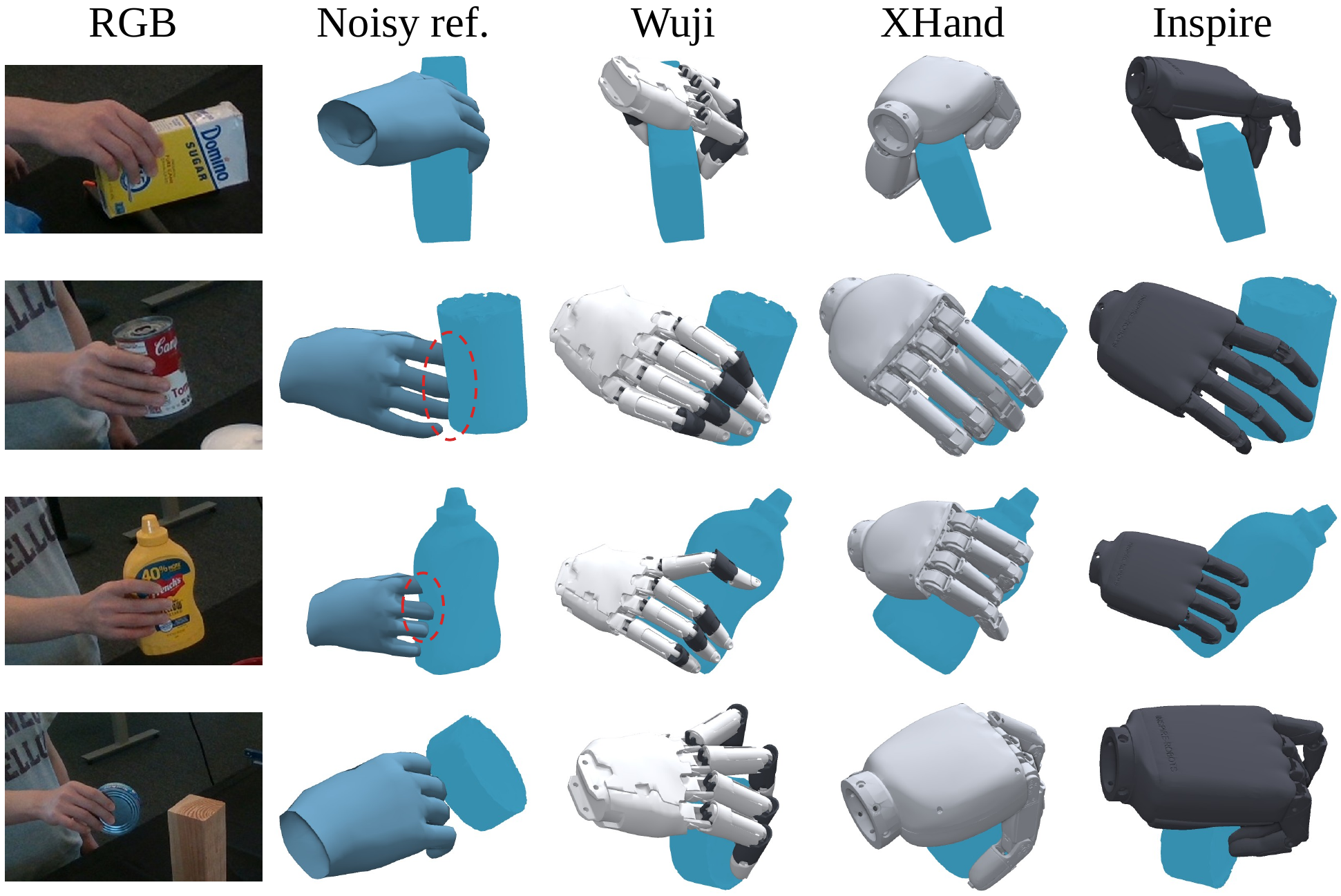}\\[4pt]
  \includegraphics[width=0.8\textwidth]{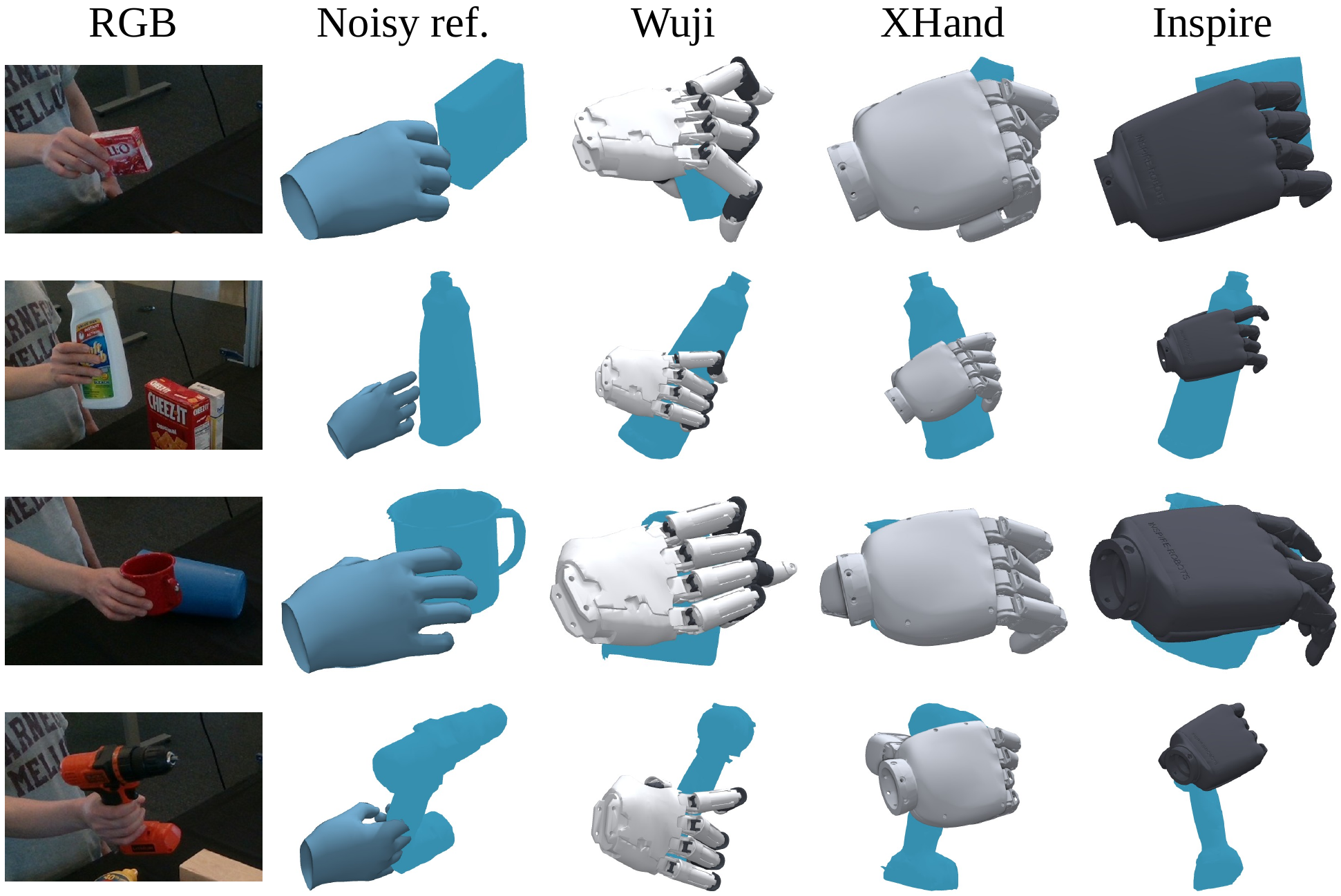}
  \caption{\textbf{Additional qualitative results on DexYCB.}
  Columns show the RGB frame, the noisy reference, and the final-frame grasps of Wuji, XHand, and Inspire.}
  \label{fig:supp_gallery}
\end{figure*}
\clearpage
}{}

\end{document}